\documentclass{article}

\PassOptionsToPackage{numbers, compress}{natbib}
\usepackage[preprint]{neurips_2026}

\usepackage{array}
\usepackage{amsmath}
\newcolumntype{R}{>{$}r<{$}}
\newcolumntype{C}{>{$}c<{$}}
\usepackage[detect-all,separate-uncertainty = true]{siunitx}
\usepackage[utf8]{inputenc} % allow utf-8 input
\usepackage[T1]{fontenc}    % use 8-bit T1 fonts
\usepackage[table]{xcolor}         % colors
\definecolor{citeblue}{rgb}{0.21,0.49,0.74}
\usepackage[pagebackref,breaklinks,colorlinks,citecolor=citeblue,linkcolor=purple]{hyperref}       % hyperlinks
\usepackage{url}            % simple URL typesetting
\usepackage{booktabs}       % professional-quality tables
\usepackage{amsfonts}       % blackboard math symbols
\usepackage{nicefrac}       % compact symbols for 1/2, etc.
\usepackage{microtype}      % microtypography
\usepackage{graphicx}
\usepackage{subcaption}
\usepackage{enumitem}
\usepackage{wrapfig}
\definecolor{lightgray}{gray}{0.94}

\newcommand{\ourmethod}{LCD$^3$\xspace}

\usepackage{amssymb}
\usepackage{amsmath,amsfonts}
\usepackage{amsthm}
\usepackage{amsopn}
\usepackage{bm} %
\usepackage{multirow}
\usepackage{tabularx}
\usepackage{float}
\usepackage{xspace}
\newcommand{\vct}[1]{\boldsymbol{#1}} %

\newcommand{\field}[1]{\mathbb{#1}}

\newcommand{\R}{\field{R}} %

\newcommand{\norm}[1]{\|#1\|}

\newcommand{\ProbOpr}[1]{\mathbb{#1}}

\newcommand{\expect}[2]{%
\ifthenelse{\equal{#2}{}}{\ProbOpr{E}_{#1}}
{\ifthenelse{\equal{#1}{}}{\ProbOpr{E}\left[#2\right]}{\ProbOpr{E}_{#1}\left[#2\right]}}} %
\newcommand{\var}[2]{%
\ifthenelse{\equal{#2}{}}{\ProbOpr{VAR}_{#1}}
{\ifthenelse{\equal{#1}{}}{\ProbOpr{VAR}\left[#2\right]}{\ProbOpr{VAR}_{#1}\left[#2\right]}}} %

\DeclareMathOperator{\argmax}{arg\,max}
\DeclareMathOperator{\argmin}{arg\,min}

\newcommand{\vx}{{\vct{x}}}

\newcommand{\vz}{{\vct{z}}}

\newcommand{\vb}{\vct{b}}

\newcommand{\vt}{\vct{t}}

\newcommand{\eat}[1]{}

\makeatletter
\DeclareRobustCommand\onedot{\futurelet\@let@token\@onedot}
\def\@onedot{\ifx\@let@token.\else.\null\fi\xspace}

\def\eg{\emph{e.g}\onedot} 
\def\ie{\emph{i.e}\onedot}

\makeatother

\definecolor{cssgreen}{rgb}{0.0, 0.5, 0.0}

\renewcommand{\paragraph}[1]{\vspace{.5em}\noindent\textbf{#1.}}

\title{LCD$^3$: Layout-Conditioned Diffusion for Dataset Distillation in Object Detection}

\author{%
  Yue Cao$^{1}$ \quad
  Mohsen Zardadi$^{2}$ \quad
  Yu Hu$^{1}$ \quad
  Yanshuo Fan$^{1}$ \\
  \bfseries Jozsef Hamari$^{2}$ \quad
  Zheng Liu$^{1\dagger}$ \quad
  Jianyang Gu$^{3\dagger}$ \quad  \\[8pt]
  $^{1}$The University of British Columbia, Canada \quad
  $^{2}$TerraSense Analytics, Canada \\
  $^{3}$The Ohio State University, USA \\[2pt]
    \texttt{\{yue.cao, yu.hu, yanshuo.fan, zheng.liu\}@ubc.ca} \\
    \texttt{\{mohsen.zardadi, jozsef.hamari\}@terrasense.ca, gu.1220@osu.edu} \\
}

\begin{document}

\maketitle

{\renewcommand{\thefootnote}{$\dagger$}%
\footnotetext{Corresponding authors.}}

\begin{abstract}
Object detection data contains a structural asymmetry that is easy to overlook in dataset distillation (DD). Each detection image couples a spatial layout with a visual realization. Layouts define detection targets through object categories and bounding boxes, while pixels instantiate these targets with particular object appearances and backgrounds. Although both forms can be redundant across a dataset, they play different roles. Layouts define the task distribution, so synthesizing them freely risks altering the detection problem. Visual realizations, on the other hand, are conditional samples attached to layouts. This motivates a separation principle: preserve and recombine layouts from the original data, then use generative priors to diversify their visual realizations. Based on this principle, we propose \ourmethod, a layout-conditioned diffusion framework for object detection DD. \ourmethod constructs composite layouts from diverse groups based on scene-level embeddings. A layout-conditioned diffusion model then generates new images from these layouts, enriching object appearance and scene realization without discarding the spatial structure needed for detection. The generation process is grounded with semantically verified object crops to retain the original visual style. Experiments show that this separation between layout and realization produces more effective distilled detection datasets. \ourmethod consistently outperforms the previous state-of-the-art, OD$^3$, across the MS COCO and PASCAL VOC benchmarks using fewer objects per distilled image, \eg, a $12.5$\% mAP50 improvement at a $0.5$\% compression ratio on PASCAL VOC. 

% Dataset distillation aims to compress large training sets into compact yet informative synthetic datasets. Although substantial progress has been made for image classification, extending it to object detection remains challenging as detection images contain multiple objects from different classes with structured spatial annotations. In this study, we observe two factors that potentially affect the quality of the distilled dataset and have not been adequately addressed: images are largely dominated by background with low foreground density, and many images share redundant scene compositions. Based on these observations, we propose a layout-conditioned diffusion framework \ourmethod for object detection dataset distillation. \ourmethod decomposes each image into its spatial layout and visual appearance. Specifically, we compose each synthetic image from four quadrants drawn from different scene clusters, so that each image simultaneously packs more foreground content and covers diverse scene types. A layout-conditioned diffusion model then generates each image, enabling increased density and diversity without sacrificing scene coherence. To prevent the generated images from drifting too far from the original appearance distribution, we ground the generation with real object crops verified through a semantic consistency check. Experiments on MS COCO and PASCAL VOC show that \ourmethod outperforms the state of the art method OD$^3$ by 5.7 mAP$_{50}$ on MS COCO at 0.25\% compression ratio and by over 12 mAP$_{50}$ on VOC at 0.5\%.
\end{abstract}

\section{Introduction}
\label{sec:intro}

% Core Idea: 

% Dataset distillation for object detection faces three compounding inefficiencies that existing methods fail to address jointly. First, information sparsity: most training images are background-dominated, so a distilled dataset of a few hundred images carries very little foreground supervision per image. Second, scene-level redundancy: many images share similar scene compositions, wasting budget on repeated layouts. Third, instance-level redundancy: same-class instances within and across images can be visually similar (e.g., a box of similar donuts), reducing the marginal supervision each instance provides. OD3 partially addresses the first problem by densely copy-pasting object crops onto a canvas to increase information density, but this destroys scene coherence, objects float in mismatched contexts with inconsistent lighting and scale. DCOD synthesizes images via model inversion but optimizes solely for feature alignment without any explicit diversity objective. UniDD provides a unified distillation framework yet likewise treats all images and instances as interchangeable, with no mechanism to encourage scene or instance variety. None of these methods explicitly optimize for diversity at either the scene or instance level, leaving the second and third inefficiencies entirely unaddressed.

Object detection requires models to learn object appearance together with spatial localization~\cite{Object_Det_Review}. Training modern detectors on large-scale datasets is expensive in both computation and storage~\cite{DINO_det,DETR,FasterRCNN}.
Dataset distillation (DD) aims to reduce this cost by condensing a large training set into a smaller set of informative samples. Although DD has made substantial progress in image classification \cite{DD_Review3,DD_Review4,Distribution_NCFM_Wang,Matching_Trajectories_Cazenavette,Minimax_diffusion_gu}, object detection remains more challenging~\cite{OD3,DCOD,UniDD}. 
Classification images are often centered around a dominant object and supervised by image-level labels. In contrast, detection images couple visual appearances with spatial layouts. As a result, distilled detection samples must preserve meaningful object placement rather than only emphasize class-discriminative visual patterns.

\begin{figure}[t]
\centering
\begin{subfigure}{0.7\textwidth}
    \includegraphics[width=1\linewidth]{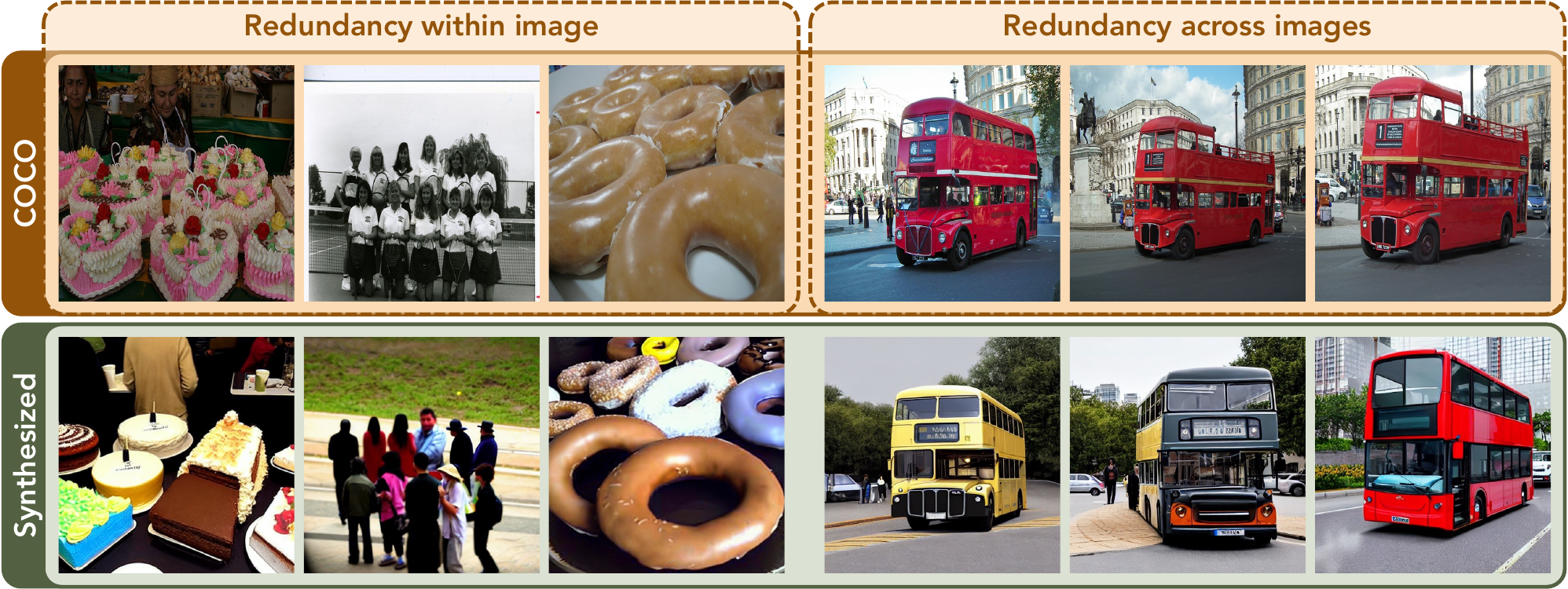}
    \caption{\label{fig:motivation-example}}
\end{subfigure}
\begin{subfigure}{0.27\textwidth}
    \includegraphics[width=1\linewidth]{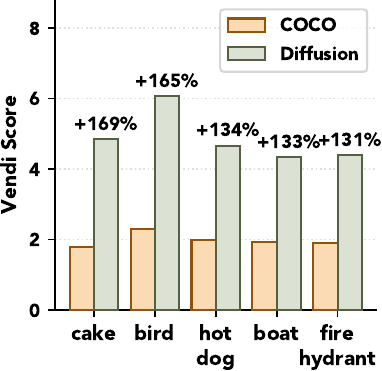}
    \caption{\label{fig:motivation-vendi}}
\end{subfigure}
\vspace{-2pt}
\caption{\label{fig:motivation} (a) Real images in COCO have redundancy both within an image and across images (top row), limiting the information density for DD. Diffusion models can generate images that preserve plausible layout structure while introducing visual variety in object appearance, background, and viewpoint (bottom row). (b) Generated images significantly increase diversity across classes.}
\vspace{-6pt}
\end{figure}

In this work, we examine object detection datasets through this lens and find recurring redundancy both within and across images. As shown in \autoref{fig:motivation-example}, multiple instances in the same image may look highly similar, and different images may share comparable backgrounds and scene layouts. When dataset distillation aims to reduce redundancy for detection, however, the asymmetrical roles of spatial layout and visual realization are easily overlooked. The layout, defined by object categories and bounding boxes, specifies the detection targets. The pixels instantiate these targets through a particular appearance and scene context. Layouts define the task distribution, so synthesizing them freely may alter the detection problem. In comparison, visual realizations are conditional samples attached to layouts, making them a more natural source of diversity.

This motivates a separation in DD between the spatial layout of a detection image and its particular visual content. If original images are condensed as fixed pixel samples, useful detection structure remains tied to redundant visual realization. In \autoref{fig:motivation-vendi}, we quantitatively show that original images in the MS COCO dataset \cite{MS_COCO} contain substantial information overlap among instances of the same class. Intriguingly, conditioning a diffusion model~\cite{GLIGEN} on the original layout can produce instances with more distinctive appearances. This suggests that the generative prior learned from large-scale pre-training can enrich visual realization while respecting detection structure. We therefore seek to preserve useful layout structure and use generative models to synthesize more diverse visual content. 

Based on this insight, we propose a layout-conditioned diffusion framework, named \ourmethod, for object detection DD. Given object categories and bounding boxes, a diffusion model synthesizes images that follow the specific layouts while varying visual appearance. The resulting distilled dataset keeps the spatial supervision needed for detector training and reduces redundancy in the visual content.
To improve layout coverage under a compact image budget, we construct scene-based composite layouts. We group original images using scene-level visual embeddings and assemble each synthetic layout from different scene groups. This design allows one distilled image to inherit layout structure from multiple source images while covering diverse scene types. The final image is rendered by diffusion, which turns the composite layout into a coherent visual sample. The generation process is further grounded with real object instances from the original dataset. For each object, we use a semantic consistency check to identify reliable crops. Verified crops serve as appearance references during generation, helping generated objects remain aligned with the original category distribution.

This formulation gives a clear distinction from existing dataset distillation methods~\cite{OD3,UniDD,RDED_Sun}. Methods that select or reuse real images preserve the fidelity of original data, but they may also retain its redundancy. 
% Methods based on direct region composition increase information density per image but destroy natural scene structure. 
Methods based on direct region composition increase information density per image but disrupt the local spatial context that is necessary for detection training. In contrast, our approach is motivated by the empirical structure of detection data itself, which preserves the compact task-relevant layout and regenerates the redundant visual realization.

Empirically, \ourmethod produces more effective compact detection datasets. It outperforms the prior SOTA OD$^3$ by $5.7$\% mAP$_{50}$ on MS COCO \cite{MS_COCO} and by $12.5$\% on PASCAL VOC \cite{VOC2007,voc2012}, using much fewer objects per distilled image. These results support the view that detection dataset distillation benefits from moving beyond image-level compression toward layout-preserving visual regeneration. By separating layout from visual contents, our framework preserves reliable spatial supervision while leveraging generative priors to produce more informative training images.

\section{Related Work}
% \subsection{Dataset Distillation}

\textbf{Dataset distillation} aims to synthesize a compact dataset that preserves the training effectiveness of a much larger one \cite{DD_Review1,DD_Review2}. Most existing methods focus on image classification, through objectives such as gradient matching \cite{Gradient_Matching_Zhao,IDC_Kim_Gradient}, distribution matching~\cite{Distribution_NCFM_Wang,DANCE_Zhang_Distribution,Wasserstein_Liu_Distribution,DM_Zhao_Distribution}, trajectory matching~\cite{Matching_Trajectories_Cazenavette}, or decoupled approaches that leverage pretrained models \cite{RDED_Sun,MGD3,Minimax_diffusion_gu,DAP_diffusion,CAO2_diffusion,TGDD_Cao}. Extending dataset distillation to object detection is more challenging, as each image contains multiple spatially annotated objects and bi-level optimization becomes prohibitive at detection-scale resolutions. DCOD \cite{DCOD} decouples the process into a Fetch stage that stores detection knowledge in model parameters, followed by a Forge stage that reconstructs images via model inversion. UniDD \cite{UniDD} proposes a universal framework spanning classification, detection, and segmentation by training a task-specific proxy to guide diffusion synthesis. OD$^3$ \cite{OD3} densely copy-pastes real object crops onto a canvas and uses an observer model to filter low-confidence candidates.
Despite their progress, these methods treat each detection image as a monolithic sample, without leveraging the distinct roles of spatial layout and visual content. 
OD$^3$ increases object density through dense copy-paste, but this disrupts the local spatial context of each object, since crops from unrelated images are overlaid with mismatched scales and lighting, and retains the visual redundancy of the original crops. Our work addresses this by preserving and recombining original layouts while using layout-conditioned diffusion to regenerate diversified visual realizations that maintain coherent spatial relationships within each quadrant.
% OD$^3$ increases object density through dense copy-paste, but this destroys natural scene structure and retains the visual 
% redundancy of the original crops. Our work addresses this by preserving and recombining original layouts while using layout-conditioned diffusion to regenerate diversified visual realizations with coherent scene structure.

% \subsection{Layout-Conditioned Image Generation}
\textbf{Layout-conditioned generation} aims to synthesize images where the spatial arrangement of objects is specified by bounding boxes or segmentation masks. Earlier GAN-based approaches \cite{Layout_GAN_1,Layout_GAN_2,Layout_GAN_3} explored generating multi-object scenes from layout or scene graph inputs but were limited in image quality and diversity. With the advent of diffusion models, controllable generation has advanced significantly. ControlNet \cite{ControlNet} injects spatial conditions such as edges, depth, or segmentation maps into pretrained diffusion models. GLIGEN \cite{GLIGEN} enables bounding box-conditioned generation through gated self-attention layers. InstanceDiffusion \cite{InstanceDiffusion} further improves instance-level control with per-object attribute specification. MS-Diffusion \cite{MS-diffusion} builds on SDXL to achieve higher-resolution layout-conditioned generation with image reference support. These advances in controllable generation provide effective tools for regenerating visual realizations from preserved detection layouts.

\section{Methodology}
\label{sec:method}

\subsection{Preliminary}
\label{sec:preliminary}
 
The objective of dataset distillation for object detection is to compress a training set $\mathcal{T} = \{(\vx_i, \mathcal{A}_i)\}_{i=1}^{N}$ of $N$ images, where $\vx_i$ is an image and $\mathcal{A}_i$ is its associated set of bounding box and class label annotations, into a compact synthetic dataset $\mathcal{S}$ with $N_{\mathcal{S}} \ll N$ images~\cite{OD3,DCOD}. The goal is that a detector trained on $\mathcal{S}$ achieves comparable performance to one trained on $\mathcal{T}$. Following prior work \cite{OD3}, we define the compression ratio as IPD (Images Per Dataset), \ie, $N_{\mathcal{S}} / N$. Formally, let $f_\theta$ denote a detector with parameters $\theta$, and let $\theta_{\mathcal{S}}$ and $\theta_{\mathcal{T}}$ denote the parameters obtained by training on $\mathcal{S}$ and $\mathcal{T}$, respectively. The distillation objective is to construct $\mathcal{S}$ such that:
\begin{equation}
\label{eq:objective}
\ell_{\text{det}}(f_{\theta_{\mathcal{S}}}, \mathcal{T}') \approx \ell_{\text{det}}(f_{\theta_{\mathcal{T}}}, \mathcal{T}'),
\end{equation}
where $\mathcal{T}'$ is the validation set and $\ell_{\text{det}}$ is the detection loss.
 
\begin{figure}
    \centering
    \includegraphics[width=1\linewidth]{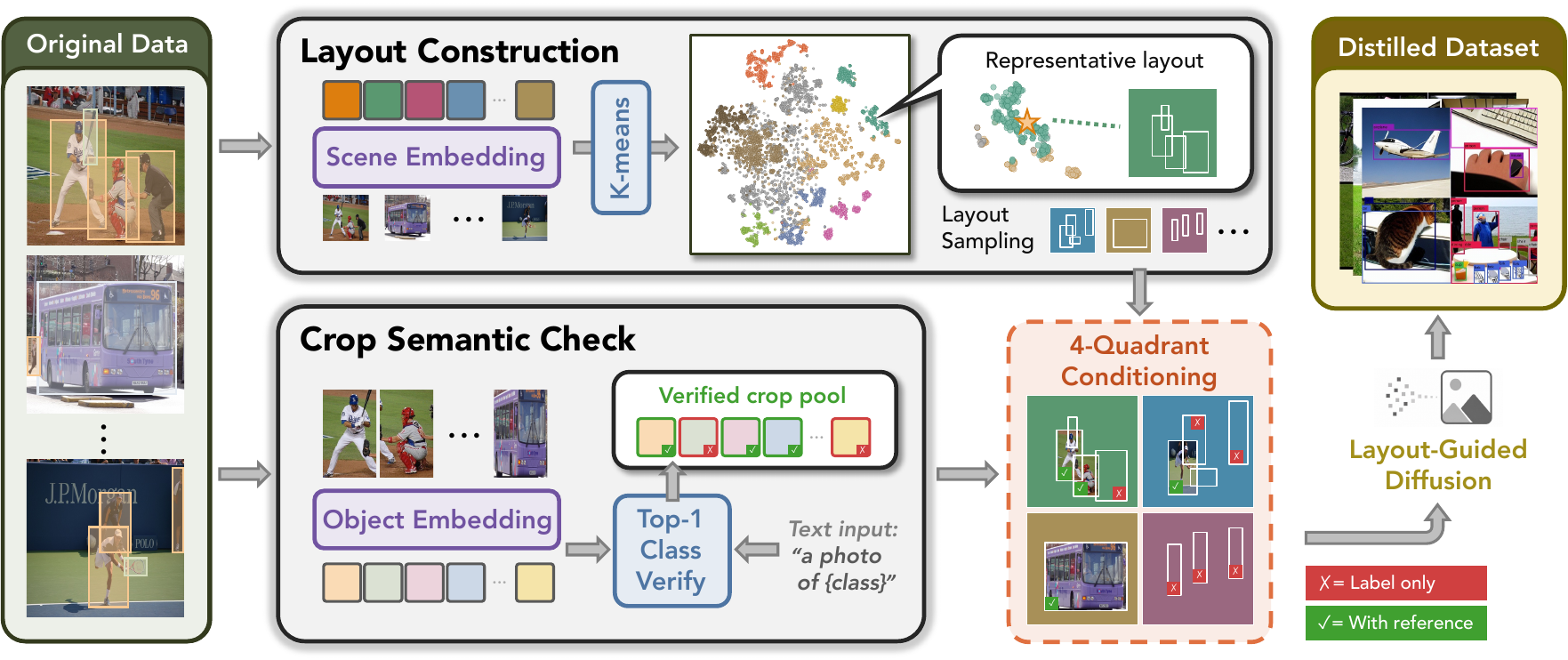}
    \caption{\textbf{Overview of the proposed pipeline}. Given original training data, the Layout Construction module extracts scene embeddings and clusters images via K-means to sample representative layouts. The Crop Semantic Check module verifies each object crop through CLIP top-1 class matching to build a clean instance pool. The selected layouts and verified crops are combined into a 4-quadrant conditioning and fed into a layout-guided diffusion model to generate the final distilled data.}
    \label{fig:pipeline}
\end{figure}

As discussed in \S\ref{sec:intro}, each detection image can be decomposed into a spatial layout and a visual realization. We define the layout of image $\vx_i$ as:
\begin{equation}
\label{eq:layout}
\mathcal{L}_i = \{(\vb_{i,k}, c_{i,k})\}_{k=1}^{K_i},
\end{equation}
where $\vb_{i,k} = (x_c, y_c, w, h)$ is the bounding box coordinates and $c_{i,k} \in \{1, \ldots, C\}$ is the class label of the $k$-th object. The layout $\mathcal{L}_i$ defines the detection targets and their spatial structure. Since layouts specify the task distribution, they should be preserved from the original data. Visual realizations, on the other hand, are conditional on layouts and can be redundant across the dataset, as shown quantitatively in \autoref{fig:motivation-vendi}. This asymmetry motivates our approach. As illustrated in~\autoref{fig:pipeline}, \ourmethod first recombines layouts from multiple source images into scene-diverse composite layouts, increasing the detection task coverage per synthetic image. Meanwhile, a crop semantic check verifies each object instance via CLIP to filter unreliable crops. A layout-conditioned diffusion model then renders each composite layout into a visually consistent image, diversifying the visual realization while preserving the intra-quadrant spatial relationships inherited from the source images.

% The objective of dataset distillation for object detection is to compress a training set $\mathcal{T} = \{(\vx_i, \mathcal{A}_i)\}_{i=1}^{N}$ of $N$ images, where $\vx_i$ is an image and $\mathcal{A}_i$ is its associated set of bounding box and class label annotations, into a compact synthetic dataset $\mathcal{S}$ with $N_{\mathcal{S}} \ll N$ images. The goal is that a detector trained on $\mathcal{S}$ achieves comparable performance to one trained on $\mathcal{T}$. Following prior work \cite{OD3}, we define the compression ratio as IPD (Images Per Dataset), \ie, $N_{\mathcal{S}} / N$. Our framework, \ourmethod, synthesizes $\mathcal{S}$ through two stages: constructing scene-diverse multi-quadrant layouts by clustering training images, and generating realistic images from these layouts using a layout-guided diffusion model. The full pipeline is illustrated in~\autoref{fig:pipeline}.

\subsection{Scene-based layout construction}
\label{sec:layout}

Since layouts encode the task-relevant detection structure, we preserve them from the original dataset and recombine them to increase layout coverage under a compact image budget. We first partition all training images into scene groups based on their scene-level embeddings. Each image $\vx_i$ is encoded by a pretrained vision model $E$ into a scene embedding $\vz_i = E(\vx_i) \in \R^d$, and we apply K-means clustering \cite{kmeans} on $\{\vz_i\}_{i=1}^{N}$ to obtain $M$ clusters $\{\mathcal{G}_1, \mathcal{G}_2, \ldots, \mathcal{G}_M\}$, where $M = N_{\mathcal{S}}$ equals the target number of synthetic images. Each cluster groups images that share similar scene characteristics, such as indoor dining scenes or outdoor street views.

Each synthetic image $\hat{\vx}_j$ is then constructed by dividing the canvas into four quadrants and filling each quadrant with the layout from a source image belonging to a different cluster. The source image's bounding box annotations are rescaled to half of the original size and placed in the corresponding quadrant position. This allows one distilled image to inherit layout structure from four different source images while covering diverse scene types, and the spatial relationships within each quadrant are preserved from the original data.

Selecting which images fill each quadrant requires balancing scene diversity with class coverage. Since the distilled dataset contains far fewer images than the original, it is important to ensure that the class distribution in $\mathcal{S}$ remains as close as possible to that of $\mathcal{T}$, so that no category is severely under-represented in the training data. Within each cluster $\mathcal{G}_m$, we first identify its medoid \cite{K-medoids}, the image whose scene embedding is closest to all others in the cluster:
\begin{equation}
\label{eq:medoid}
\vx_m^* = \argmin_{\vx_i \in \mathcal{G}_m} \sum_{\vx_j \in \mathcal{G}_m} \norm{\vz_i - \vz_j}^2.
\end{equation}
This most representative image of each scene group is assigned to one quadrant slot first, ensuring that the core visual characteristic of each cluster is preserved. The remaining slots are then filled to align the class distribution of $\mathcal{S}$ with $\mathcal{T}$. Let $n_c^{\mathcal{T}}$ and $N^{\mathcal{T}}$ denote the number of instances of class $c$ and the total number of instances in the original dataset, and $n_c^{\mathcal{S}}$ and $N^{\mathcal{S}}$ the corresponding counts accumulated across all currently selected images. For each unfilled slot, we greedily select the image that maximally reduces the total class deficit:
\begin{equation}
\label{eq:deficit}
\vx^* = \argmax_{\vx_i \in \mathcal{G}_m} \sum_{c=1}^{C} n_c(\vx_i) \cdot \max\!\left(0, \; \frac{n_c^{\mathcal{T}}}{N^{\mathcal{T}}} - \frac{n_c^{\mathcal{S}}}{N^{\mathcal{S}}}\right),
\end{equation}
where $n_c(\vx_i)$ is the number of instances of class $c$ in image $\vx_i$. The ratio $n_c^{\mathcal{T}} / N^{\mathcal{T}}$ represents the target class proportion, and the $\max$ operator ensures that classes already sufficiently represented do not contribute to the score. Once the class distribution is sufficiently aligned, the remaining slots are filled by random sampling within each cluster. This formulation encourages the distilled dataset to approximate the class distribution of $\mathcal{T}$ while maintaining scene diversity across quadrants. Additional details of the layout construction are provided in \S\ref{sec:appendix_layout}.

\subsection{Instance-Grounded Image Synthesis}
\label{sec:generation}

Given a composite layout from \S\ref{sec:layout}, we need to generate a realistic image with objects faithfully placed at their designated locations. Purely layout-conditioned generation can produce coherent scenes but lacks control over individual object appearances. Without explicit guidance, the generated objects may deviate from the visual distribution of the original training data, introducing a domain gap that harms downstream detector training. To mitigate this, we use real crops from the original images as appearance references during generation.
 
To filter out low-quality crops in the original dataset, such as heavily occluded, truncated, or ambiguous instances, we introduce a semantic consistency filtering step. We encode each crop $o_{i,k}$ and all $C$ class names using a frozen CLIP model \cite{CLIP}, with $\phi_v(\cdot)$ and $\phi_t(\cdot)$ denoting the visual and text encoders, respectively. For each crop, we perform a zero-shot classification prediction:
\begin{equation}
\label{eq:clip_pred}
p(o_{i,k}) = \argmax_{c \in \{1, \ldots, C\}} \; \text{sim}\left(\phi_v(o_{i,k}), \; \phi_t(c)\right),
\end{equation}
where $\text{sim}(\cdot, \cdot)$ is cosine similarity. A crop is accepted into a verified reference pool $\mathcal{R}$ only if $p(o_{i,k}) = c_{i,k}$, where $c_{i,k}$ is the ground-truth class label. This top-1 matching criterion is more robust than a fixed cosine similarity threshold, as raw similarity magnitudes vary substantially across classes.
We include the analysis on this semantic verification step in \S\ref{sec:appendix_crop_verification}.
 
We then feed the assembled layout to a layout-guided diffusion model $G$. For each bounding box $\hat{\vb}_k$ in the layout, if its corresponding source crop passes the filtering above (\ie, $o_{i,k} \in \mathcal{R}$), the crop serves as an appearance reference; otherwise, the object is generated using only its class name and bounding box as conditioning. The generation process can be expressed as:
\begin{equation}
\label{eq:generation}
\hat{\vx}_j = G(\mathcal{L}_j, \mathcal{R}_j, \vt_j),
\end{equation}
where $\mathcal{L}_j = \{(\hat{\vb}_k, \hat{c}_k)\}$ is the composite layout containing bounding boxes and class labels, $\mathcal{R}_j = \{o_{i,k} \mid o_{i,k} \in \mathcal{R}\}$ is the set of verified reference crops, and $\vt_j$ is the text prompt derived from the class names in $\mathcal{L}_j$.
 
Since diffusion models do not perfectly comply with every spatial constraint, following OD$^3$~\cite{OD3}, we apply a pretrained object detection observer model $D_{\text{obs}}$ (More detailed in \S\ref{sec:appendix_observer}). We retain all detections whose confidence score exceeds a threshold $\tau_c=0.2$, yielding the final annotations:
\begin{equation}
\label{eq:observer}
\hat{\mathcal{A}}_j = \{(\vb_l^{\text{det}}, c_l^{\text{det}}) \mid s_l^{\text{det}} \geq \tau_c\}.
\end{equation}
This ensures that the annotations faithfully reflect the actual visual content of the synthesized images. We provide a sensitivity analysis of $\tau_c$ in~\S\ref{sec:appendix_observer_confidence}.

\section{Experiments}
\subsection{Experimental Setup}\label{sec:experimental_setup}

Following the literature \cite{OD3,UniDD,DCOD}, we evaluate \ourmethod on two detection benchmarks: MS COCO \cite{MS_COCO} and PASCAL VOC \cite{VOC2007,voc2012}. On COCO, we distill from the train2017 split and evaluate on val2017 using mAP, mAP$_{50}$, and mAP$_{75}$. On VOC, we distill from the combined train-val splits of VOC 2007 and 2012 and evaluate on the VOC 2007 test set using mAP50. We consider compression ratios (IPD) of $0.25$\%, $0.5$\%, and $1.0$\% for COCO, and $0.5$\%, $1.0$\%, and $2.0$\% for VOC.

For image generation, we experiment with two layout-guided diffusion models: GLIGEN based on Stable Diffusion 1.5 \cite{GLIGEN,LDM}, generating images at $512 \times 512$ resolution, and MS-Diffusion based on SDXL \cite{MS-diffusion,SDXL}, generating at $768 \times 768$ resolution.  For each model, we report results with two scene embedding variants for clustering: CLIP and DINOv2 \cite{CLIP,Dinov2}. For the semantic consistency filtering, we use CLIP. We use a DINO observer model $D_{\text{obs}}$ \cite{DINO_det} to perform quality checks. We adopt the same training configuration as OD$^3$ \cite{OD3},  including the data augmentation pipeline from mmdetection \cite{mmdetection} with RandomResize to $1333 \times 800$ for COCO and $1000 \times 600$ for VOC. We evaluate under both hard-label and soft-label settings, where the soft labels are produced via PKD \cite{PKD} from a Faster R-CNN-R101 teacher to a Faster R-CNN-R50 student \cite{FasterRCNN}. Note that OD$^3$ only reports results under the soft-label setting; we additionally include hard-label evaluation for a more comprehensive comparison. We train detectors for 280 epochs under the hard-label setting and 190 epochs under the soft-label setting with SGD, using 2 NVIDIA V100 GPUs. All results are averaged over 3 runs and reported with standard deviations. Since only OD$^3$ provides publicly available code, we reproduce their results under the same evaluation protocol for a fair comparison. 
% Results for the other methods are taken directly from their respective publications \cite{UniDD,DCOD}.

\subsection{Comparison with State-of-the-art Methods}
\label{sec:comparison}

\begin{table}[t]
\centering
\caption{\textbf{Performance comparison on MS COCO}. The compression ratios range from 0.25\% to 1.0\%. The evaluation model is Faster R-CNN-R50, the soft-label teacher is Faster R-CNN-R101, and the observer model for annotation filtering is a DINO detector. -C and -D denote CLIP and DINOv2 as the scene embedding for clustering, respectively.}
\label{tab:coco_main}
\small
\setlength{\tabcolsep}{5pt}
\vspace{2pt}
\resizebox{1.0\textwidth}{!}{%
\begin{tabular}{@{}c|l|ccc|ccc|ccc@{}}
\toprule
\multirow{2}{*}{Label} & \multirow{2}{*}{Method} 
  & \multicolumn{3}{c|}{IPD = 0.25\%} & \multicolumn{3}{c|}{IPD = 0.5\%} & \multicolumn{3}{c}{IPD = 1.0\%} \\
  & & mAP\% & mAP$_{50}$\% & mAP$_{75}$\% & mAP\% & mAP$_{50}$\% & mAP$_{75}$\% & mAP\% & mAP$_{50}$\% & mAP$_{75}$\% \\
\midrule
\multirow{11}{*}{Hard}
  & Random          & $0.5_{\pm0.1}$  & $1.7_{\pm0.3}$  & --  & $3.7_{\pm0.2}$  & $10.1_{\pm0.3}$ & -- & $7.2_{\pm0.8}$  & $17.3_{\pm0.9}$ &   --   \\
  
  & Uniform         & $0.8_{\pm0.2}$  & $2.4_{\pm0.5}$  & --  & $3.4_{\pm0.4}$  & $9.5_{\pm0.6}$ & -- & $7.4_{\pm0.5}$  & $17.6_{\pm0.5}$ &   --   \\
  
  & K-Center         & $0.4_{\pm0.1}$  & $1.5_{\pm0.2}$  & --  & $3.2_{\pm0.5}$  & $9.3_{\pm0.5}$ & -- & $6.1_{\pm0.3}$  & $15.4_{\pm0.6}$ &   --   \\
  
  & Herding          & $0.5_{\pm0.1}$  & $1.8_{\pm0.4}$  & --  & $3.5_{\pm0.3}$  & $9.7_{\pm0.3}$ & -- &$6.7_{\pm0.4}$ & $16.3_{\pm0.7}$  & --   \\
  
  & DCOD             & --  & --  & --  & $3.7_{\pm0.3}$  & $8.4_{\pm0.2}$ & -- & $6.1_{\pm0.4}$  & $13.5_{\pm0.3}$ &   --  \\
  
  & UniDD          & $4.5_{\pm0.3}$  & $10.3_{\pm0.4}$  & --  & $7.1_{\pm0.4}$  & $16.9_{\pm0.3}$ & -- & $10.8_{\pm0.4}$  & $22.5_{\pm0.5}$ & --  \\
  
  & OD$^3$          & $5.5_{\pm0.3}$  & $12.9_{\pm0.5}$  & $3.9_{\pm0.2}$  & $8.8_{\pm0.1}$  & $19.3_{\pm0.3}$ & $7.0_{\pm0.3}$ & $11.2_{\pm0.3}$  & $23.4_{\pm0.3}$ &   $9.6_{\pm0.3}$   \\
  
  \rowcolor{lightgray} \cellcolor{white} & \ourmethod (GLIGEN-C)              & $6.4_{\pm0.5}$  & $13.9_{\pm0.9}$  & $5.2_{\pm0.4}$  & $9.2_{\pm0.4}$  & $18.3_{\pm0.7}$ & $8.3_{\pm0.4}$ & $11.2_{\pm0.5}$  & $20.2_{\pm0.7}$ &   $11.1_{\pm0.5}$     \\

  \rowcolor{lightgray} \cellcolor{white} & \ourmethod (GLIGEN-D)              & $6.6_{\pm0.7}$  & $14.3_{\pm1.5}$  & $5.5_{\pm0.6}$  & $9.5_{\pm0.3}$  & $19.0_{\pm0.6}$ & $8.6_{\pm0.4}$ & $10.8_{\pm0.3}$  & $20.4_{\pm0.6}$ &   $10.2_{\pm0.4}$     \\

  \rowcolor{lightgray} \cellcolor{white} & \ourmethod (MS-Diff-C)            & $6.8_{\pm0.3}$  & $15.8_{\pm0.6}$  & $4.9_{\pm0.3}$  & $9.5_{\pm0.2}$  & $20.0_{\pm0.2}$ & $7.8_{\pm0.3}$ & $12.5_{\pm0.1}$  & $\mathbf{24.8}_{\pm0.3}$ &   $\mathbf{11.5}_{\pm0.2}$     \\
  
  \rowcolor{lightgray} \cellcolor{white} & \ourmethod (MS-Diff-D)            & $\mathbf{8.7}_{\pm0.3}$  & $\mathbf{16.8}_{\pm0.6}$  & $\mathbf{6.8}_{\pm0.3}$  & $\mathbf{10.4}_{\pm0.3}$  & $\mathbf{20.6}_{\pm0.4}$ & $\mathbf{9.6}_{\pm0.4}$ & $\mathbf{12.6}_{\pm0.1}$  & $24.7_{\pm0.1}$ &   $11.3_{\pm0.2}$     \\
\midrule

  & OD$^3$   & $11.9_{\pm0.3}$ & $23.4_{\pm0.8}$ & $10.8_{\pm0.3}$ & $17.8_{\pm0.2}$ & $33.2_{\pm0.2}$ & $17.1_{\pm0.1}$ & $21.5_{\pm0.3}$ & $38.9_{\pm0.3}$ & $21.3_{\pm0.3}$ \\
  
  \rowcolor{lightgray} \cellcolor{white}  & \ourmethod (GLIGEN-C)              & $14.2_{\pm0.3}$  & $26.2_{\pm0.4}$  & $14.0_{\pm0.3}$  & $18.6_{\pm0.2}$  & $32.2_{\pm0.4}$ & $19.0_{\pm0.2}$ & $23.6_{\pm0.1}$  & $38.0_{\pm0.2}$ &   $25.0_{\pm0.2}$     \\

  \rowcolor{lightgray} \cellcolor{white} & \ourmethod (GLIGEN-D)              & $14.0_{\pm0.2}$  & $25.7_{\pm0.4}$  & $13.7_{\pm0.2}$  & $18.8_{\pm0.2}$  & $32.8_{\pm0.5}$ & $19.1_{\pm0.3}$ & $23.7_{\pm0.1}$  & $38.1_{\pm0.1}$ &   $\mathbf{25.2}_{\pm0.1}$     \\
  
  \rowcolor{lightgray} \cellcolor{white}  & \ourmethod (MS-Diff-C)             & $14.7_{\pm0.1}$  & $27.5_{\pm0.2}$  & $14.2_{\pm0.1}$  & $19.3_{\pm0.3}$  & $34.1_{\pm0.4}$ & $19.6_{\pm0.1}$ & $23.6_{\pm0.2}$  & $39.7_{\pm0.2}$ &   $24.8_{\pm0.2}$   \\
  
  \rowcolor{lightgray} \cellcolor{white} \multirow{-5}{*}{Soft} & \ourmethod (MS-Diff-D)             & $\mathbf{16.3}_{\pm0.2}$  & $\mathbf{29.1}_{\pm0.3}$  & $\mathbf{16.5}_{\pm0.4}$  & $\mathbf{21.1}_{\pm0.3}$  & $\mathbf{35.9}_{\pm0.4}$ & $\mathbf{22.1}_{\pm0.3}$ & $\mathbf{23.8}_{\pm0.2}$  & $\mathbf{40.1}_{\pm0.3}$ &   $24.9_{\pm0.1}$   \\
  
\midrule
\multicolumn{2}{c|}{Whole Dataset (Hard)} & $38.4$  & $59.0$ &  $42.0$ & $38.4$  & $59.0$ &  $42.0$& $38.4$  & $59.0$ &  $42.0$   \\
\bottomrule
\end{tabular}
}
\vspace{-6pt}
\end{table}

\begin{table}[t]
\centering
\caption{\textbf{Performance comparison on PASCAL VOC} (mAP$_{50}$\%). The evaluation model and soft-label teacher are both Faster R-CNN-R50. The observer model for annotation filtering is a DINO detector. -C and -D denote CLIP and DINOv2 as the scene embedding for clustering, respectively.}
\label{tab:voc_main}
\small
\setlength{\tabcolsep}{5pt}
\vspace{2pt}
\begin{tabular}{@{}l|l|ccc@{}}
\toprule
Label & Method & IPD=$0.5$\% & IPD=$1.0$\% & IPD=$2.0$\% \\
\midrule
\multirow{9}{*}{Hard}
  & Random        & $3.1_{\pm0.4}$  & $13.7_{\pm0.6}$  & $34.3_{\pm0.5}$  \\
  & Uniform      & $3.4_{\pm0.3}$  & $17.7_{\pm0.4}$  & $36.2_{\pm0.4}$  \\
  & K-Center      & $2.1_{\pm0.3}$  & $12.3_{\pm0.3}$  & $29.3_{\pm0.6}$  \\
  & Herding      & $2.4_{\pm0.2}$  & $11.9_{\pm0.5}$  & $28.7_{\pm0.7}$  \\
  & UniDD         & $22.3_{\pm0.6}$ & $38.9_{\pm0.7}$ & $48.5_{\pm0.6}$   \\
  & OD$^3$         & $21.7_{\pm0.4}$ & $36.2_{\pm0.4}$ & $48.4_{\pm0.9}$ \\
  \rowcolor{lightgray} \cellcolor{white} & \ourmethod (GLIGEN-C)            & $31.0_{\pm2.1}$ & $44.0_{\pm0.8}$ & $50.7_{\pm0.9}$   \\
  \rowcolor{lightgray} \cellcolor{white} & \ourmethod (GLIGEN-D)            & $34.0_{\pm1.7}$ & $44.1_{\pm0.7}$ & $50.0_{\pm1.1}$   \\
  \rowcolor{lightgray} \cellcolor{white} & \ourmethod (MS-Diff-C)           & $\mathbf{34.2}_{\pm0.6}$ & $45.6_{\pm1.8}$ & $\mathbf{55.1}_{\pm1.4}$  \\
  \rowcolor{lightgray} \cellcolor{white} & \ourmethod (MS-Diff-D)           & $33.5_{\pm2.4}$ & $\mathbf{46.1}_{\pm1.7}$ & $54.8_{\pm0.5}$  \\
\midrule

  & OD$^3$         & $54.1_{\pm0.5}$ & $61.0_{\pm0.3}$ & $65.3_{\pm0.3}$   \\
  
  \rowcolor{lightgray} \cellcolor{white} & \ourmethod (GLIGEN-C)           & $59.4_{\pm1.2}$ & $67.8_{\pm0.3}$ & $72.1_{\pm0.4}$  \\

  \rowcolor{lightgray} \cellcolor{white} & \ourmethod (GLIGEN-D)            & $59.6_{\pm1.1}$ & $67.3_{\pm0.2}$ & $71.4_{\pm0.5}$   \\
  
  \rowcolor{lightgray} \cellcolor{white} & \ourmethod (MS-Diff-C)            & $61.5_{\pm1.2}$ & $68.2_{\pm0.8}$ & $\mathbf{74.1}_{\pm0.2}$   \\
  
  \rowcolor{lightgray} \cellcolor{white} \multirow{-5}{*}{Soft} & \ourmethod (MS-Diff-D)           & $\mathbf{61.6}_{\pm0.9}$ & $\mathbf{68.8}_{\pm0.7}$ & $73.4_{\pm0.7}$  \\
\midrule
\multicolumn{2}{c|}{Whole Dataset (Hard)} & \multicolumn{3}{c}{$80.4$} \\
\bottomrule
\end{tabular}
\vspace{-6pt}
\end{table}
\paragraph{Comparison on MS COCO} \autoref{tab:coco_main} reports the results on MS COCO \cite{MS_COCO}. Under the hard-label setting, \ourmethod with MS-Diffusion outperforms all baselines across compression ratios. The advantage is most notable at the lowest compression ratio, where our best variant outperforms OD$^3$ \cite{OD3} by $3.2$\% mAP and $3.9$\% mAP$_{50}$. As the compression ratio increases to $1.0$\%, the gap narrows to around $1.4$\% mAP, but our method remains the best. The $1.0$\% IPD setting provides around 1,200 training samples, making the differences between methods smaller, as all approaches have sufficient data to cover more of the visual distribution. 
Under the soft-label setting, where knowledge distillation provides richer supervision, our method maintains a clear lead, surpassing OD$^3$ by $4.4$\% mAP and $5.7$\% mAP$_{50}$ at $0.25$\% IPD. It is noteworthy that the gap under the soft-label setting is larger than under hard labels at the same compression ratio. One possible explanation is that soft labels are generated by a teacher model extracting features on the synthesized images, and since the images generated by \ourmethod are visually closer to real samples, the teacher produces higher-quality feature responses compared to OD$^3$'s copy-paste images, which contain unnatural artifacts that may degrade the teacher's supervision signal.

\paragraph{Comparison on PASCAL VOC} \autoref{tab:voc_main} presents results on PASCAL VOC \cite{VOC2007,voc2012}, where our method shows even larger improvements over the baselines compared to COCO. Under the hard-label setting at $0.5$\% IPD, \ourmethod outperforms the state-of-the-art baseline OD$^3$ \cite{OD3} by $12.5$\% mAP$_{50}$. We attribute this to the difference in dataset scale: VOC contains approximately $16.5$k training images, so $0.5$\% IPD corresponds to roughly $80$ synthetic images, whereas the same ratio on COCO yields around $590$ images. With such a small data budget, the preserved layout and enhanced visual diversity of our 4-quadrant composition become even more critical for covering the dataset's structural information. Under the soft-label setting, \ourmethod leads OD$^3$ by $7.5$\% mAP$_{50}$ at $0.5$\% IPD, with the gains remaining consistent as the IPD increases.

\begin{table}[t]
\centering
\caption{\textbf{Cross-architecture evaluation on MS COCO} at 1.0\% IPD. The distilled dataset is generated once and used to train different detector architectures. All models use ResNet-50 backbone\cite{Resnet}.}
\label{tab:cross_arch}
\small
\setlength{\tabcolsep}{4pt}
\vspace{2pt}
\begin{tabular}{@{}l|ccc|ccc@{}}
\toprule
\multirow{2}{*}{Target Detector}
  & \multicolumn{3}{c|}{OD$^3$} & \multicolumn{3}{c}{\ourmethod (MS-Diff-C)} \\
  & mAP\% & mAP$_{50}$\% & mAP$_{75}$\% & mAP\% & mAP$_{50}$\% & mAP$_{75}$\% \\
\midrule
Faster R-CNN    & $11.2_{\pm0.3}$  & $23.4_{\pm0.3}$ & $9.6_{\pm0.3}$ & $\mathbf{12.5}_{\pm0.1}$ & $\mathbf{24.8}_{\pm0.3}$ & $\mathbf{11.5}_{\pm0.2}$ \\
RetinaNet       & $4.3_{\pm1.8}$  & $9.5_{\pm3.7}$ & $3.4_{\pm1.5}$ & $\mathbf{10.0}_{\pm0.8}$ & $\mathbf{18.8}_{\pm1.5}$ & $\mathbf{9.5}_{\pm0.8}$ \\
FCOS      & $8.5_{\pm0.8}$  & $16.5_{\pm1.3}$ & $7.7_{\pm0.9}$ & $\mathbf{13.3}_{\pm0.1}$ & $\mathbf{24.1}_{\pm0.1}$ & $\mathbf{13.0}_{\pm0.1}$ \\
DINO            & $6.3_{\pm0.2}$  & $10.7_{\pm0.3}$ & $6.5_{\pm0.2}$ & $\mathbf{14.4}_{\pm0.2}$ & $\mathbf{23.9}_{\pm0.2}$ & $\mathbf{14.5}_{\pm0.1}$ \\
\bottomrule
\end{tabular}
\vspace{-6pt}
\end{table}

\paragraph{Cross-architecture generalization}
A practical requirement for distilled datasets is that they should generalize across different detector architectures, rather than being tied to the specific model used during synthesis. \autoref{tab:cross_arch} evaluates this by training four different detectors on the same distilled dataset generated at 1.0\% IPD on COCO. The detectors span two-stage (Faster R-CNN) \cite{FasterRCNN}, one-stage (RetinaNet, FCOS) \cite{RetinaNet,FCOS}, and transformer-detector (DINO) \cite{DINO_det} architectures.

The result shows that \ourmethod consistently outperforms OD$^3$ \cite{OD3} across all four architectures, with especially large gains on RetinaNet, FCOS, and DINO. It is worth noting that OD$^3$ performs reasonably on Faster R-CNN but degrades significantly on the other three architectures, whereas \ourmethod maintains stable performance across all detectors. This difference can be attributed to a structural distinction in pipeline design: OD$^3$ relies on a single Faster R-CNN detector for both object selection during synthesis and annotation cleaning, and its data may be shaped by architecture biases at multiple stages. In contrast, our layout construction and image generation are detector-agnostic, with a detector involved only in the final cleaning step, resulting in a distilled dataset with stronger cross-architecture transferability. We present detailed statistics of the distilled data in \S\ref{sec:appendix_statistics}.

% \begin{figure}
%     \centering
%     \includegraphics[width=1\linewidth]{img/Qualitative.pdf}
%     \caption{\textbf{Qualitative comparison} between original data, OD3, and our method. Our distilled images provide significantly better layout preservation and lower redundancy than OD$^3$.}
%     \label{fig:Qualitative}
% \end{figure}

\paragraph{Cross-domain generalization}
We also evaluate the effectiveness of LCD$^3$ when the diffusion prior is not aligned with the target domain. The evaluation is conducted on HRRSD \cite{HRRSD}, a remote sensing detection benchmark with 21,761 aerial images and 13 categories. We distill from the official training set and evaluate on the test split at 0.5\% IPD. The generator is the unmodified MS-Diffusion, and the observer is LAE-DINO \cite{LAE-DINO}, an open-vocabulary detector for remote sensing. As shown in \autoref{tab:cross_domain}, LCD3 outperforms the selection baselines by a large margin. The framework transfers because the domain appearance does not come from the text prior alone. Both the layouts and the verified reference crops are drawn from the real target-domain data, so the generator performs conditional rendering anchored on real in-domain pixels. For domains that lie far outside natural-image priors, the generator can be directly replaced by one pre-trained or fine-tuned on the target domain without changing the pipeline.

\begin{table}[t]
\centering
\caption{Cross-domain evaluation on HRRSD at 0.5\% IPD. The generator is the unmodified MS-Diffusion, and the observer is LAE-DINO}
\label{tab:cross_domain}
\small
\setlength{\tabcolsep}{4pt}
\vspace{2pt}
\begin{tabular}{@{}l|ccc@{}}
\toprule
Method & mAP\% & mAP$_{50}$\% & mAP$_{75}$\% \\
\midrule
Random   & $1.1_{\pm0.3}$ & $4.0_{\pm1.2}$ & $0.3_{\pm0.0}$ \\
Uniform  & $1.5_{\pm0.4}$ & $4.0_{\pm0.6}$ & $0.7_{\pm0.6}$ \\
\ourmethod (MS-Diff-D) & $\mathbf{7.2}_{\pm0.1}$ & $\mathbf{16.4}_{\pm0.5}$ & $\mathbf{5.3}_{\pm0.1}$ \\
\bottomrule
\end{tabular}
\vspace{-6pt}
\end{table}

\subsection{Ablation Study and Analysis}

\begin{table}[t]
\centering
\caption{\textbf{(a) Component ablation}. SC: Scene construction; MQ: Multi-Quadrants; IF: Instance Filter; Diff: Diffusion generation. Results are reported on COCO with LCD$^3$ (MS-Diff-D) at 0.25\% IPD. \textbf{(b) Ablation on scene embedding for clustering}. Results are reported in mAP$_{50}$(\%) on VOC using MS-Diffusion.}
\small
\setlength{\tabcolsep}{5pt}
\begin{subtable}{0.465\textwidth}
\caption{
\label{tab:ablation_component}}
\resizebox{\textwidth}{!}{%
\begin{tabular}{cccc|ccc}
\toprule
SC & MQ & IF & Diff & mAP\% & mAP$_{50}$\% & mAP$_{75}$\% \\
\midrule
--         & --         & --         & \checkmark & $5.1_{\pm0.1}$ & $11.2_{\pm0.7}$ & $3.8_{\pm0.1}$ \\
\checkmark & --         & --         & \checkmark & $5.4_{\pm0.0}$ & $11.9_{\pm0.1}$ & $4.3_{\pm0.1}$ \\
--         & \checkmark & --         & \checkmark & $5.8_{\pm0.1}$ & $13.7_{\pm0.1}$ & $3.9_{\pm0.2}$ \\
\checkmark & \checkmark & --         & \checkmark & $7.3_{\pm0.2}$ & $15.2_{\pm0.6}$ & $6.1_{\pm0.1}$ \\
\checkmark & \checkmark & --         & --         & $5.1_{\pm0.1}$ & $10.8_{\pm0.4}$ & $3.9_{\pm0.2}$ \\
\checkmark & \checkmark & \checkmark & \checkmark & $\mathbf{8.7}_{\pm0.3}$ & $\mathbf{16.8}_{\pm0.6}$ & $\mathbf{6.8}_{\pm0.3}$ \\
\bottomrule
\end{tabular}
}
\end{subtable}
\hfill
\begin{subtable}{0.525\textwidth}
\caption{
\label{tab:ablation_scene_emb}}
\vspace{4pt}
\resizebox{\textwidth}{!}{%
\begin{tabular}{@{}l|ccc@{}}
\toprule
Scene Embedding & IPD = 0.5\% & IPD = 1\% & Time/image \\
\midrule
Hand-crafted  & $33.0_{\pm2.4}$ & $44.7_{\pm1.4}$ & \textbf{0.3} ms \\
CLIP          & $34.2_{\pm0.6}$ & $45.6_{\pm1.8}$ & 6.9 ms \\
DINOv2        & $33.5_{\pm2.4}$ & $46.1_{\pm1.7}$ & 13.8 ms \\
SAM 3             & $\mathbf{38.2}_{\pm1.1}$ & $\mathbf{48.8}_{\pm0.4}$ & 421.6 ms \\
\bottomrule
\end{tabular}
}
\end{subtable}
%}

\end{table}

\paragraph{Contributions of \ourmethod components}
We incrementally add each component of \ourmethod at $0.25$\% IPD on COCO \cite{MS_COCO} to evaluate their individual contributions, as shown in \autoref{tab:ablation_component}. The baseline uses MS-Diffusion \cite{MS-diffusion} with single-image layouts and no filtering. Adding scene-based layout construction alone provides a modest improvement, as it diversifies the scene composition of the layouts while the number of objects per image remains unchanged. Multi-quadrant composition alone provides a $2.5$\% mAP$_{50}$ gain, and combining the two components improves the baseline by $4.0$\% mAP$_{50}$, which indicates that the two components are complementary. To isolate the contribution of the visual regeneration, we further replace the generated images with the original pixels of the selected real images under the identical SC and MQ configuration, which drops the result from $15.2$\% to $10.8$\% mAP$_{50}$. Finally, the instance filtering contributes a further $1.6$\% mAP$_{50}$, validating its role in ensuring reference quality for the generation process.

\paragraph{Scene embedding comparison}
We compare four embedding choices for the scene clustering step in \autoref{tab:ablation_scene_emb}: a hand-crafted vector that concatenates per-class object counts, total object count, and mean object area for each image, CLIP, DINOv2, and SAM 3 \cite{CLIP,Dinov2,SAM3}. Among pretrained model embeddings, all three outperform the hand-crafted baseline, confirming that learned representations capture richer scene-level information for clustering. SAM 3 achieves the best performance by a notable margin, reaching $38.2$\% mAP$_{50}$ at $0.5$\% IPD compared to $34.2$\% for CLIP and $33.5$\% for DINOv2. However, as a segmentation model, SAM 3's encoder expects an input resolution of $1008 \times 1008$ to produce pixel-level features, whereas CLIP and DINOv2 operate at $224 \times 224$ for image-level encoding. This results in SAM 3 taking approximately 60$\times$ longer to embed the same dataset. This presents a trade-off between clustering quality and processing efficiency. We adopt CLIP and DINOv2 in our main experiments, while SAM 3 serves as an upper bound that demonstrates the potential of higher-quality scene representations for layout construction.

\begin{table}[t]
\centering
\caption{\textbf{(a) Ablation on layout construction strategy.} Each synthetic image consists of four quadrants. \textit{Cluster sampling}: whether quadrants draw from the same or different scene clusters. \textit{Layout selection}: how the source image is chosen within each cluster. Results on COCO at 0.5\% IPD using MS-Diff-D. \textbf{(b) Impact of the number of sub-images per synthetic image.} We compare diffusion-generated images with directly resized and combined real images to isolate the contribution of diffusion. Results are reported in mAP(\%) on COCO at 0.25\% IPD.}

\small
\setlength{\tabcolsep}{5pt}
\begin{subtable}{0.64\textwidth}
\caption{\label{tab:ablation_cluster}}
\resizebox{\textwidth}{!}{
\begin{tabular}{@{}ll|ccc@{}}
\toprule
Cluster Sampling & Layout Selection & mAP\% & mAP$_{50}$\% & mAP$_{75}$\% \\
\midrule
Single cluster   & Random          & $9.1_{\pm0.9}$  & $19.4_{\pm1.9}$    & $7.4_{\pm0.7}$    \\
Diverse clusters & Random          & $9.6_{\pm0.1}$  & $20.3_{\pm0.2}$    & $7.7_{\pm0.1}$    \\
Diverse clusters & Class-balanced  & $\mathbf{10.4}_{\pm0.3}$  & $\mathbf{20.6}_{\pm0.4}$    & $\mathbf{9.6}_{\pm0.4}$    \\
\bottomrule
\end{tabular}
}
\end{subtable}
\hfill
\begin{subtable}{0.35\textwidth}
\caption{\label{tab:ablation_quadrant}}
\resizebox{\textwidth}{!}{
\begin{tabular}{@{}c|cc@{}}
\toprule
\# Sub-image & Direct Paste & Diffusion \\
\midrule
1         & $3.3_{\pm0.7}$  & $\mathbf{6.2}_{\pm0.2}$  \\
4         & $5.1_{\pm0.1}$  & $\mathbf{8.7}_{\pm0.3}$  \\
9         & $5.7_{\pm0.3}$  & $\mathbf{7.5}_{\pm0.1}$  \\
\bottomrule
\end{tabular}
}
\end{subtable}
\end{table}

\paragraph{Layout construction strategy}
We evaluate different strategies within the layout construction module in~\autoref{tab:ablation_cluster}, examining whether scene diversity across quadrants and class-balanced layout sampling can improve the downstream training accuracy of the generated images. In the first configuration, all four quadrants come from a single cluster and layouts are randomly selected, meaning each synthetic image contains visually similar scenes. In the second, quadrants are drawn from four different clusters but still with random layout selection. The third configuration is the one applied in our main pipeline, where diverse clusters are combined with class-balanced selection that matches the original dataset's class distribution. The results show that switching from single to diverse clusters improves mAP by $0.5$\% at $0.5$\% IPD, and further adopting class-balanced selection adds another $0.8$\% mAP, confirming that both scene diversity and category coverage contribute to the final performance.

\begin{figure}[t]
\centering
\begin{subfigure}{0.63\textwidth}
    \includegraphics[width=1\linewidth]{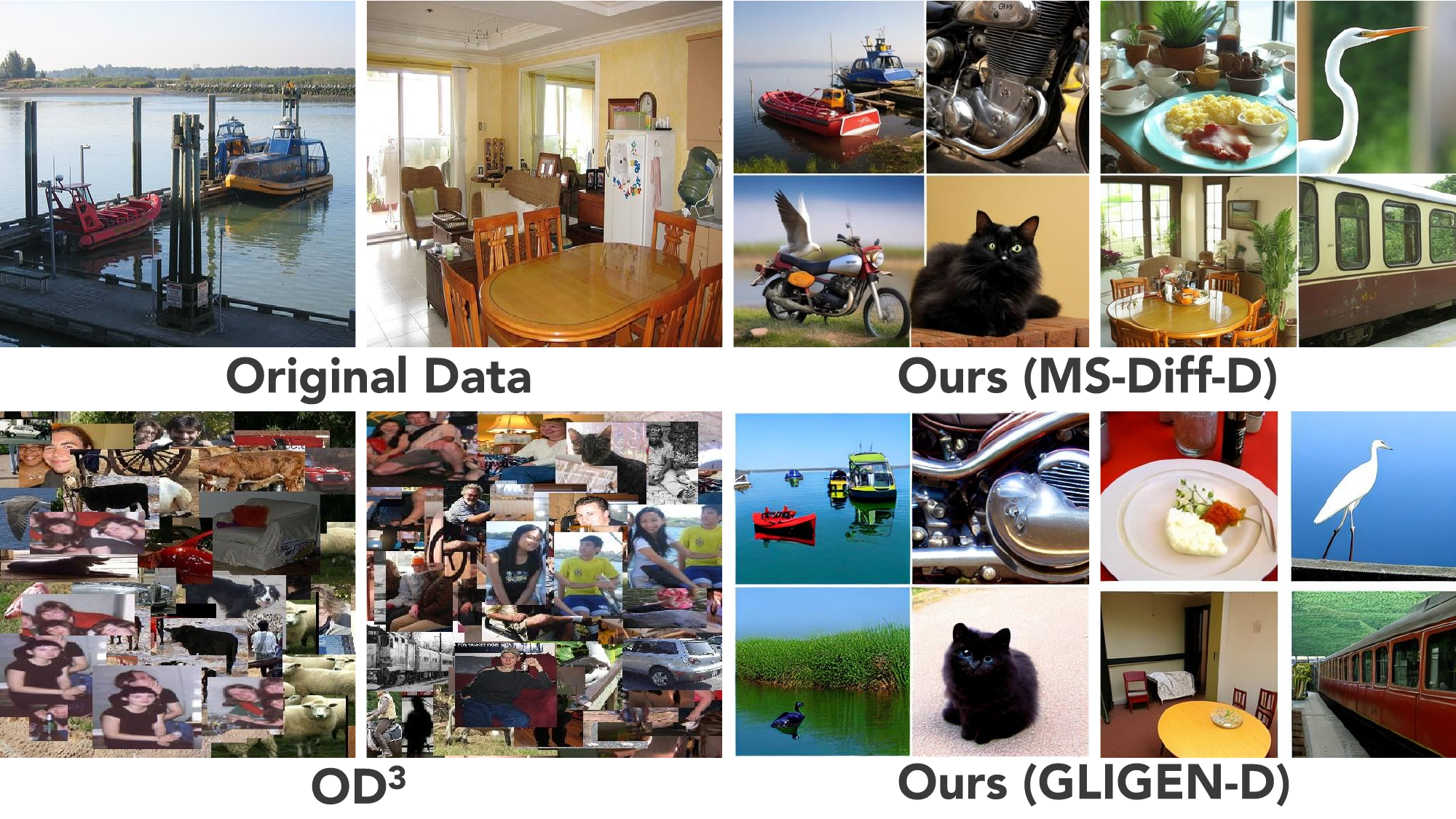}
    \caption{\label{fig:Qualitative}}
\end{subfigure}
\begin{subfigure}{0.35\textwidth}
    \includegraphics[width=1\linewidth]{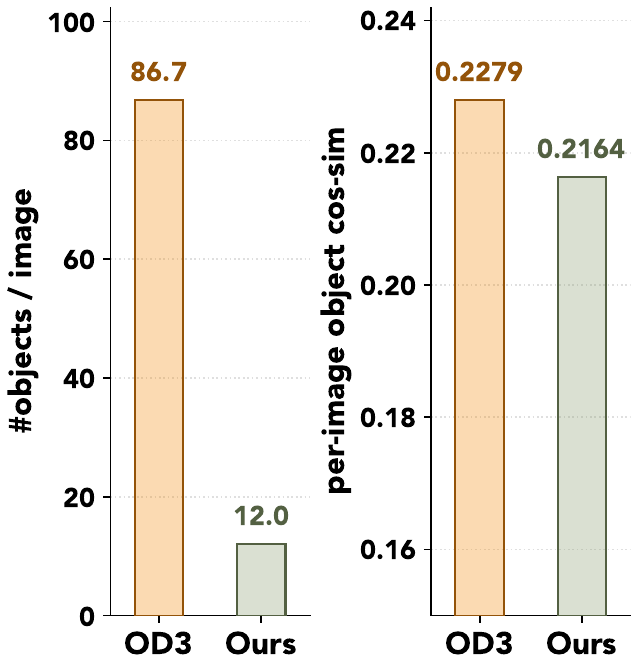}
    \caption{\label{fig:Diversity_test}}
\end{subfigure}
\vspace{-2pt}
\caption{\label{fig:motivation} (a) \textbf{Qualitative comparison} between original data, OD3, and our method. Our distilled images provide significantly better layout preservation and lower redundancy than OD$^3$ (More in \S\ref{sec:appendix_qualitative}). (b) \textbf{Density vs.\ diversity of synthetic images.} Our method uses significantly fewer objects per image yet achieves lower per-image object similarity, reflecting higher object diversity with less redundancy.}
\vspace{-6pt}
\end{figure}

\paragraph{Number of sub-images and effect of diffusion}
The number of sub-images controls the trade-off between scene diversity per image and per-quadrant resolution. We compare $1\times 1$, $2\times 2$, and $3\times 3$ grids in~\autoref{tab:ablation_quadrant}, along with a direct paste baseline that resizes and combines real images without diffusion. The $2\times 2$ setting yields the best overall performance, confirming the benefit of packing diverse scenes into a single image under tight image budgets. Diffusion-generated images show better performance than direct paste across all grid sizes, demonstrating the contribution beyond the layout composition alone. The advantage is greatest at $2\times 2$ and narrows at $3\times 3$, as the reduced per-quadrant resolution limits the diffusion model's ability to generate fine-grained details. Based on these results, the $2\times 2$ design with diffusion is selected as the default configuration.

\paragraph{Qualitative comparison}
In addition to quantitative evaluation, we compare the distilled data qualitatively. \autoref{fig:Qualitative}  presents a visual comparison between OD$^3$ and our methods. Each original training image captures a single scene with a limited number of objects, which means that under strict compression budgets, the distilled dataset can only cover a small fraction of the available visual contexts. OD$^3$ addresses this by densely packing object crops onto a single canvas, but the resulting images exhibit severe visual artifacts: objects of vastly different scales and contexts overlap with inconsistent lighting and unnatural spatial arrangements, breaking the local spatial context that each object originally inhabited. Moreover, OD$^3$ directly copies real object crops without deduplication, leading to redundant object appearances across the distilled dataset. In contrast, \ourmethod synthesizes images containing multiple distinct scene types across quadrants, reflecting the effectiveness of our scene-based clustering in covering a broad range of visual contexts. Within each quadrant, the generated content preserves the original spatial relationships among co-occurring objects, including relative positions, scales, and background context, demonstrating that layout-conditioned diffusion can produce locally coherent scenes while introducing visual diversity across the dataset.

% images synthesized by \ourmethod visibly contain multiple distinct scene types within each image, such as waterfront, indoor dining, and wildlife scenes co-existing across different quadrants. This directly reflects the effectiveness of our scene-based clustering strategy, which ensures that each synthetic image covers a broad range of visual contexts rather than repeating similar compositions. Within each quadrant, the generated content maintains natural scene structure with realistic object placement and spatial context, demonstrating that diffusion-based generation preserves scene coherence while producing diversified visual realizations from the preserved layouts.
\paragraph{Density vs.\ diversity analysis}
We further conduct a statistical analysis on the object count and diversity between our method and OD$^3$, with results shown in \autoref{fig:Diversity_test}. OD$^3$ packs an average of $86.7$ objects per image through dense copy-paste, whereas our method contains only $12$ objects per image. Despite this significantly lower count, our distilled images achieve a lower per-image object cosine similarity of $0.2164$ compared to $0.2279$ for OD$^3$, indicating that our method captures greater object diversity with substantially less redundancy.
More empirical results are in \S\ref{sec:appendix_empirical}.

\section{Conclusion}\label{sec:conclusion}

We presented \ourmethod, a layout-conditioned diffusion framework for dataset distillation in object detection. Our approach is motivated by the observation that detection images exhibit a structural asymmetry between spatial layouts and visual realizations: layouts define the detection task and should be preserved and diversified, while visual realizations can be redundant across the dataset and benefit from regeneration. Building on this separation principle, \ourmethod recombines original layouts from diverse scene groups into composite images to increase layout coverage, and uses layout-conditioned diffusion to render diversified visual realizations while maintaining coherent scene structure. The generation process is further grounded with semantically verified real object crops to retain alignment with the original visual distribution. Experiments on MS COCO and PASCAL VOC demonstrate consistent improvements over existing methods across multiple compression ratios and detector architectures, supporting the effectiveness of layout-preserving visual regeneration as a principled approach to dataset distillation for object detection.

\textbf{Limitations and future work.}
Our work has two limitations. First, we only evaluate on the object detection task, although the layout-conditioned generation framework is not inherently task-specific. Second, the number of sub-images per composite canvas is fixed for all images, ignoring the varying complexity of individual scene layouts. In future work, we plan to extend the framework to other dense prediction tasks such as instance segmentation, evaluate it on domains far outside natural-image priors, such as medical imaging, and explore adaptive grid strategies that adjust the partition based on scene content.

\begin{ack}
This work was supported by the Mitacs Accelerate Program (Grant No. IT42711), by TerraSense Analytics, and in part by grants from the US National Science Foundation (OAC-2118240, HDR Institute: Imageomics).
\end{ack}

{
    \small
    \bibliographystyle{unsrtnat}
    \bibliography{main}
}

%%%%%%%%%%%%%%%%%%%%%%%%%%%%%%%%%%%%%%%%%%%%%%%%%%%%%%%%%%%%
\clearpage
\appendix

\section*{Appendix}
The Appendix is organized as follows:
\begin{itemize}[leftmargin=18pt,nosep]
    \item In \S\ref{sec:appendix_layout}, we present detailed instructions for the layout construction step to help reproduce the experimental results.
    \item In \S\ref{sec:appendix_statistics}, we illustrate the statistics of the distilled detection samples.
    \item In \S\ref{sec:appendix_empirical}, we show more empirical results, including the ablation on random layout construction, parameter analysis,  and inference efficiency analysis.
    \item In \S\ref{sec:appendix_crop_verification}, we provide the analysis on crop semantic verification.
    \item In \S\ref{sec:appendix_observer}, we analyze the choice of observer model.
    \item In \S\ref{sec:appendix_qualitative}, we show more distilled data samples produced by our method.
    \item In \S\ref{sec:appendix_broader_impact}, we discuss potential societal impacts of the proposed method.
\end{itemize}

% \section{Quadrant Coordinate Transformation}
% \label{sec:appendix_quadrant}
 
% Here we provide the details of the bounding box coordinate transformation used in the multi-quadrant layout construction described in \S\ref{sec:layout}. For a source image $\vx_i$ assigned to quadrant $Q$ of the synthetic image $\hat{\vx}_j$, we transform its bounding box annotations to fit the quadrant. Let $\vb = (x_c, y_c, w, h)$ be a normalized bounding box in $\vx_i$. The transformed box in $\hat{\vx}_j$ is:
% \begin{equation}
% \label{eq:quadrant}
% \hat{\vb} = \left(\frac{x_c}{2} + \delta_x, \; \frac{y_c}{2} + \delta_y, \; \frac{w}{2}, \; \frac{h}{2}\right),
% \end{equation}
% where $(\delta_x, \delta_y) \in \{(0, 0), (0.5, 0), (0, 0.5), (0.5, 0.5)\}$ are the quadrant offsets for $\{\text{TL}, \text{TR}, \text{BL}, \text{BR}\}$, respectively. Each bounding box is rescaled to half resolution in both dimensions and shifted to the corresponding quadrant position within the synthetic image.

\section{Additional Details of the Layout Construction}
\label{sec:appendix_layout}

We provide additional details on the layout construction process described in \S\ref{sec:layout}, covering the cluster-to-quadrant assignment, the per-slot image selection, the text prompt construction, and the coordinate transformation.

\paragraph{Cluster-to-quadrant assignment}
Since there are $M$ synthetic images each requiring four quadrants, the total number of slots is $4M$. With $M$ clusters, each cluster is assigned to exactly four slots. We construct a deck of $4M$ cluster indices where each cluster ID appears four times and deal it into $M$ groups of four. To ensure no canvas contains duplicate cluster IDs, we perform a single forward pass of pairwise swaps: whenever a slot duplicates a cluster ID already present in its group, we exchange it with a compatible slot from a later group.

\paragraph{Per-slot image selection}
Image selection fills the $4M$ slots in three phases. In Phase 1, we place the medoid of each cluster into its first assigned quadrant slot and update the running class accumulators $n_c^{\mathcal{S}}$ and $N^{\mathcal{S}}$, so that all subsequent scoring reflects the instances already committed to the dataset. In Phase 2, the remaining $3M$ slots are sorted by each cluster's aggregate class deficit in descending order, and for each slot, we score candidate images within the assigned cluster via~\autoref{eq:deficit} and place the top-scoring candidate. When multiple candidates yield the same score, ties are broken by the image order stored in the cluster file. Phase 3 activates once the running class distribution is sufficiently close to the target distribution for all classes; the remaining slots are then filled by uniform random sampling within each assigned cluster.

\paragraph{Text prompt construction}
The text prompt for each composite layout uses a quadrant-explicit template that specifies both position and content: ``\texttt{top-left: [classes], top-right: [classes], bottom-left: [classes], bottom-right: [classes]}'', where each quadrant's entry lists the object count and class name for all instances in that quadrant (e.g., ``\texttt{2 person 1 dog}''), sorted alphabetically. The same class appearing in different quadrants is listed in each, since quadrants represent distinct sub-scenes. 

\paragraph{Quadrant coordinate transformation}
For a source image $\vx_i$ assigned to quadrant $Q$ of the synthetic image $\hat{\vx}_j$, we transform its bounding box annotations to fit the quadrant. Let $\vb = (x_c, y_c, w, h)$ be a normalized bounding box in $\vx_i$. The transformed box in $\hat{\vx}_j$ is:
\begin{equation}
\label{eq:quadrant}
\hat{\vb} = \left(\frac{x_c}{2} + \delta_x, \; \frac{y_c}{2} + \delta_y, \; \frac{w}{2}, \; \frac{h}{2}\right),
\end{equation}
where $(\delta_x, \delta_y) \in \{(0, 0), (0.5, 0), (0, 0.5), (0.5, 0.5)\}$ are the quadrant offsets for $\{\text{TL}, \text{TR}, \text{BL}, \text{BR}\}$, respectively. Each bounding box is rescaled to half resolution in both dimensions and shifted to the corresponding quadrant position within the synthetic image.

\section{Statistics of the Distilled Data}\label{sec:appendix_statistics}
\begin{figure}
    \centering
    \includegraphics[width=0.7\linewidth]{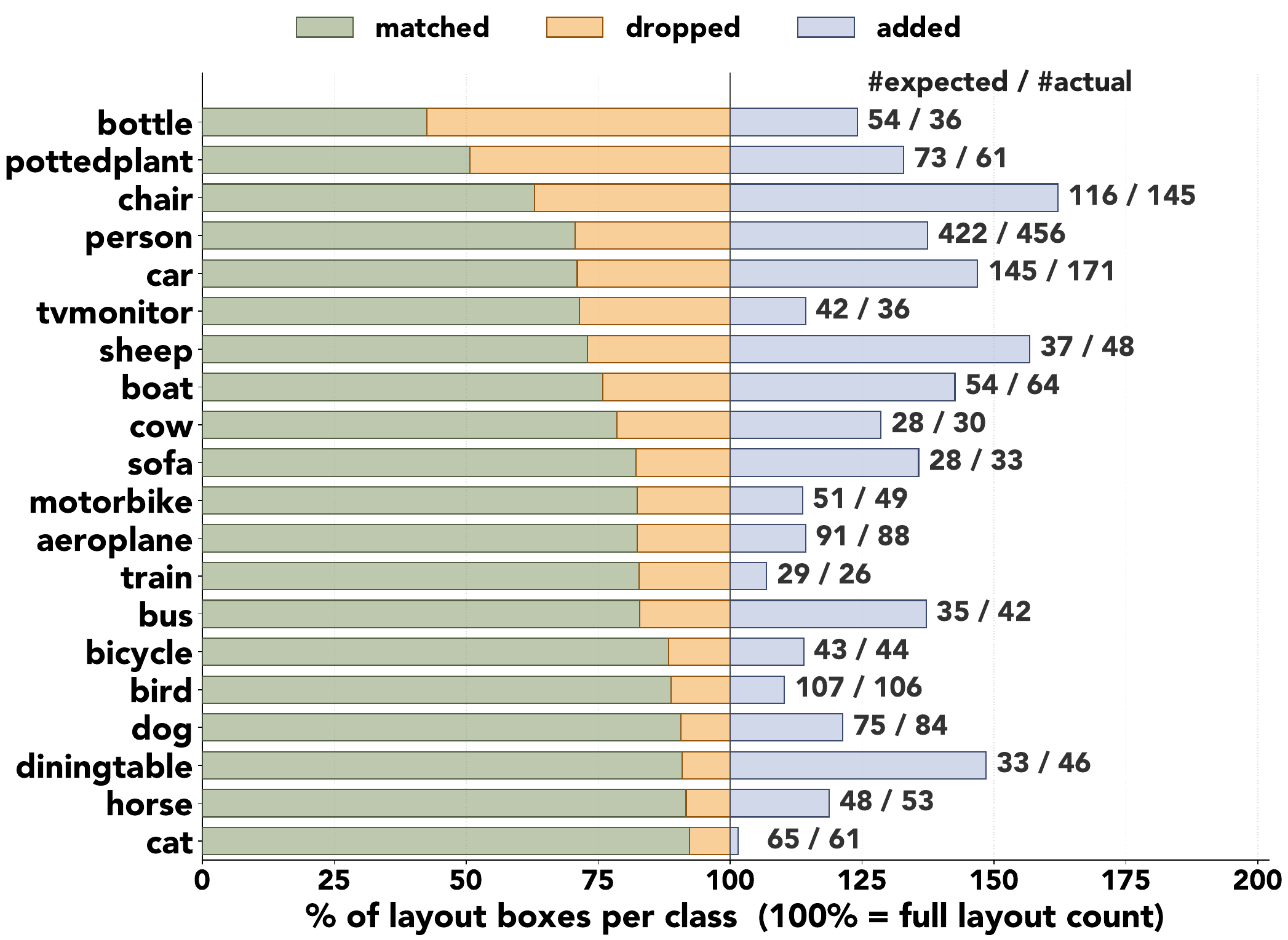}
    \caption{\textbf{The class-wise sample distribution} on PASCAL VOC at $0.5$\% IPD. ``Matched'': final annotation with $\ge 0.3$ IoU with an original conditioning bounding box. ``Dropped'': original box without matched final annotation. ``Added'': final annotation without matched original box. Overall, the final annotations broadly preserve the intended class distribution while recovering additional plausible objects in categories that commonly appear in groups.
    \label{fig:Layout_fidelity}}
    \vspace{-8pt}
\end{figure}

We summarize the distribution of the distilled dataset on PASCAL VOC at $0.5$\% IPD in \autoref{fig:Layout_fidelity}. For each class, we match the original detection layout to the final annotations in the distilled images. A box is marked as ``matched'' if it matches a final annotation with IoU $\ge0.3$, as generated objects may not exactly align with the conditioning boxes after diffusion rendering. Original boxes with no matched final annotations are marked as ``dropped,'' and final annotations without matched original boxes are marked as ``added.'' 
Across most classes, most of the layout boxes are successfully matched, confirming that the diffusion model reliably generates objects at the specified locations. Classes with low matched ratios are generally small objects, such as \textit{bottle} and \textit{pottedplant}. It is challenging for diffusion models to generate these objects at the precise location. Many classes yield more annotated objects than the originally specified conditioning. These classes, including \textit{chair}, \textit{sheep}, and \textit{boat}, are objects that typically appear in groups in natural scenes. The diffusion model leverages its learned scene priors to generate additional instances of these objects beyond what the layout explicitly specifies, and the observer successfully recovers them as extra training signals. Overall, the resulting class distribution matches that of the original layout conditioning.

% We analyze how faithfully the final generated images reflect the intended layout on PASCAL VOC at 0.5\% IPD, with results shown in \autoref{fig:Layout_fidelity}. For each class, we match every layout box to the observer's detections and categorize the outcome into four types. A box is marked as verified if it matches an observer detection with IoU $\geq$ 0.5, or verified with low confidence if the IoU falls between 0.3 and 0.5. Boxes with no matching detection are marked as failed. Additionally, we record bonus detections where the observer identifies new objects that were not specified in the layout. Across most classes, the vast majority of layout boxes are successfully verified, confirming that the diffusion models reliably generate objects at the specified locations. Classes with lower verified rates such as \textit{bottle} and \textit{pottedplant} tend to involve small objects that are harder for the diffusion model to render precisely. Notably, the number of bonus detections exceeds the number of failed boxes for nearly every class, meaning the final dataset contains more valid instances than the layout originally specified. Classes with the highest bonus counts, such as \textit{chair}, \textit{sheep}, and \textit{boat}, are objects that typically appear in groups in natural scenes. The diffusion model leverages its learned scene priors to generate additional instances of these objects beyond what the layout explicitly specifies, and the observer successfully recovers them as extra training signal.

\begin{figure}[h]
    \centering
    \includegraphics[width=0.9\linewidth]{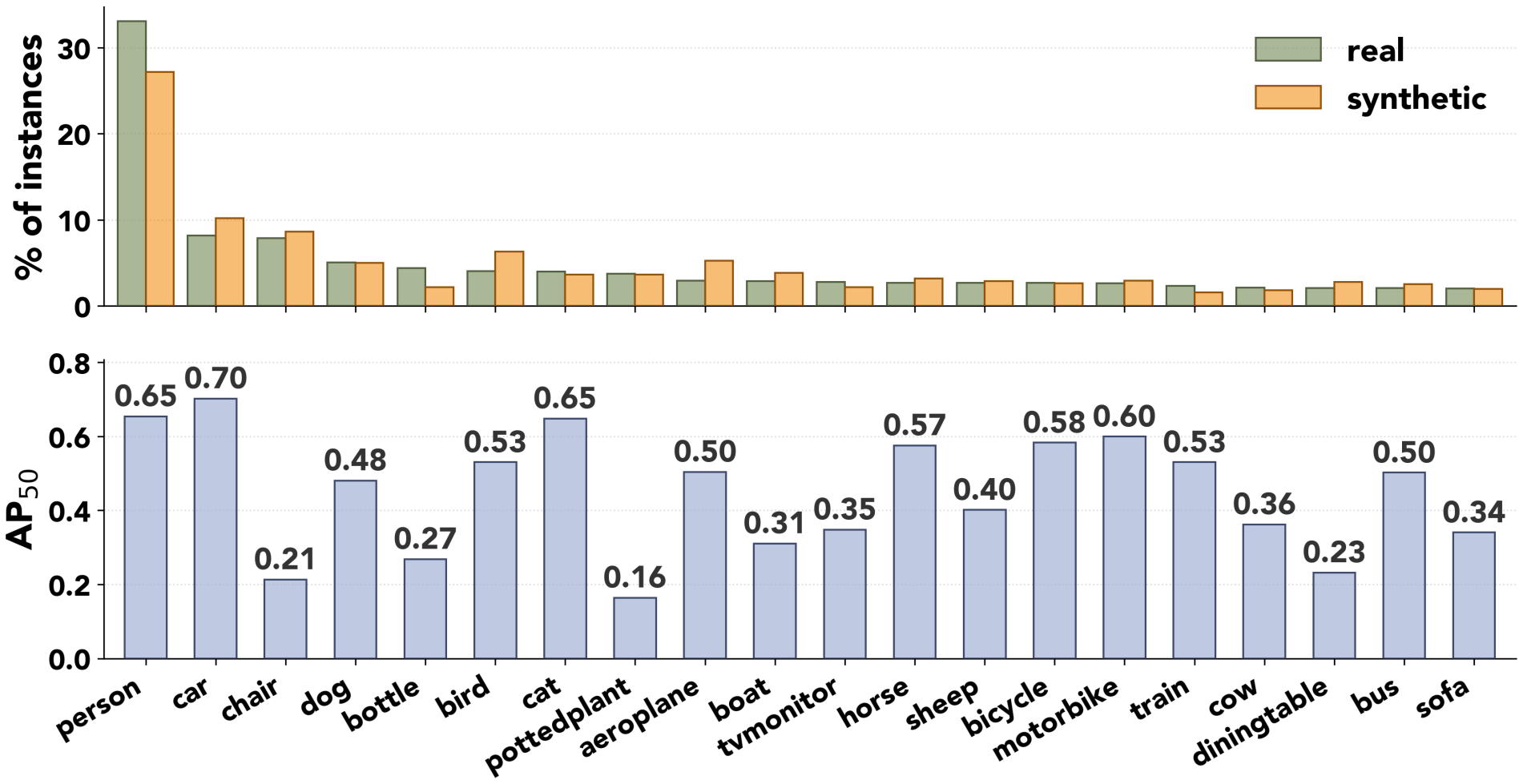}
    \caption{\textbf{Class distribution and per-class detection performance} of the distilled dataset. The upper panel compares the distribution of real and distilled data. The lower panel reports per-class AP$_{50}$ of the detector trained on the distilled dataset.}
    \label{fig:class-distribution}
\end{figure}

We further compare the class distribution of the distilled dataset and the full original dataset. As shown in \autoref{fig:class-distribution}, the distilled set faithfully recovers the original data distribution, especially for the long-tailed classes. It suggests that the layout construction and annotation cleaning do not severely distort the original category structure. The largest difference appears for dominant categories such as person, where the distilled set has a lower proportion than the real set. 

The per-class AP$_{50}$ results in the lower panel of \autoref{fig:class-distribution} show that class distribution does not have a strong correlation with detection performance. Some categories with moderate or small instance shares achieve strong AP$_{50}$, indicating that the generated samples provide effective visual and spatial supervision for these classes. 

\section{More Empirical Results}\label{sec:appendix_empirical}
\subsection{Ablation on Random Layout Construction}
\label{sec:appendix_random_layout}
In this paper, we propose to preserve the layouts of the original images and synthesize specific visual realizations with generative models. \autoref{tab:ablation_quadrant} demonstrates that synthesizing more diverse content based on the original layout yields improved performance. We further investigate the necessity of using real layouts from original images as generation conditioning. In \autoref{tab:ablation_layout_source}, we compare constructing random layouts as the generation conditioning with our strategy. The results show that using real layouts yields a consistent advantage over random layouts. This observation is consistent with our advantage over OD$^3$, further proving the importance of maintaining the informative spatial structure of the original data.
\begin{table}[h]
\centering
\caption{\textbf{Comparison between random layouts and real layouts} as generation conditioning. Results are based on MS-Diffusion-D, evaluated with Faster R-CNN-50 on COCO at 0.25\% IPD.}
\label{tab:ablation_layout_source}
\small
\setlength{\tabcolsep}{6pt}
\vspace{2pt}
\begin{tabular}{@{}l|ccc@{}}
\toprule
Layout Construction & mAP\% & mAP$_{50}$\% & mAP$_{75}$\% \\
\midrule
Random layout  & $6.1_{\pm0.6}$ & $14.0_{\pm1.6}$ & $4.2_{\pm0.4}$ \\
Real layout    & $\mathbf{8.7}_{\pm0.3}$ & $\mathbf{16.8}_{\pm0.6}$ & $\mathbf{6.8}_{\pm0.3}$  \\
\bottomrule
\end{tabular}
\end{table}

\subsection{Parameter Analysis on Observer Confidence Threshold}
\label{sec:appendix_observer_confidence}
We study the sensitivity of the observer confidence threshold $\tau_c$ introduced in \S\ref{sec:generation}. As reported in~\autoref{tab:ablation_observer}, a low threshold with $\tau_c = 0.1$ admits noisy detections that introduce incorrect annotations, while a high threshold with $\tau_c = 0.5$ aggressively filters out valid objects, reducing annotation density. The optimal threshold of $\tau_c = 0.2$ balances these two effects, and the results are consistent across both $0.25$\% and $0.5$\% IPD. The results are also aligned with the observation in~\cite{OD3}.
\begin{table}[h]
\centering
\caption{\textbf{Impact of different observer cleaning thresholds}. Results are based on MS-Diffusion-D, evaluated with Faster R-CNN-50 on COCO.}
\label{tab:ablation_observer}
\small
\setlength{\tabcolsep}{4pt}
\vspace{2pt}
\begin{tabular}{@{}c|ccc|ccc@{}}
\toprule
\multirow{2}{*}{Threshold}
  & \multicolumn{3}{c|}{IPD=0.25\%} & \multicolumn{3}{c}{IPD=0.5\%} \\
  & mAP\% & mAP$_{50}$\% & mAP$_{75}$\% & mAP\% & mAP$_{50}$\% & mAP$_{75}$\% \\
\midrule
0.1  & $7.6_{\pm0.3}$ & $16.3_{\pm0.5}$ & $6.2_{\pm0.4}$ & $9.7_{\pm0.3}$ & $19.7_{\pm0.4}$ & $8.5_{\pm0.5}$ \\
0.2  & $\mathbf{8.7}_{\pm0.3}$ & $\mathbf{16.8}_{\pm0.6}$ & $\mathbf{6.8}_{\pm0.3}$ & $\mathbf{10.4}_{\pm0.3}$ & $\mathbf{20.6}_{\pm0.4}$ & $\mathbf{9.6}_{\pm0.4}$ \\
0.3  & $7.8_{\pm0.2}$ & $16.1_{\pm0.4}$ & $6.7_{\pm0.1}$ & $9.9_{\pm0.3}$ & $19.4_{\pm0.4}$ & $9.1_{\pm0.4}$ \\
0.5  & $6.4_{\pm0.4}$ & $12.8_{\pm0.8}$ & $5.6_{\pm0.5}$ & $7.9_{\pm0.2}$ & $15.4_{\pm0.8}$ & $7.2_{\pm0.5}$ \\
\bottomrule
\end{tabular}
\end{table}

\subsection{Efficiency Analysis}
\label{sec:appendix_time}
We analyze the synthesis efficiency of \ourmethod (MS-Diff-D) on PASCAL VOC at $0.5$\% IPD, with all experiments conducted on a single NVIDIA V100 GPU. Our framework requires no training and completes the entire synthesis pipeline in approximately $1{,}844$ seconds. The dominant cost is the diffusion generation step at roughly $13$ seconds per image, while the remaining steps, including CLIP-based instance verification, scene embedding extraction, and observer-based post-processing, are comparatively lightweight. Under the same setting, OD$^3$~\cite{OD3} takes approximately $2{,}022$ seconds in total. Its primary bottleneck is the object selection and placement stage, which costs roughly $23$ seconds per image due to the large number of random placement attempts per object candidate. As datasets scale to larger benchmarks such as COCO, the time cost of this repeated trial-and-error placement becomes increasingly expensive, whereas our layout construction scales more favorably to larger datasets.

\section{Crop Semantic Verification Analysis}
\label{sec:appendix_crop_verification}
\begin{figure}[h]
\centering
\begin{subfigure}{0.49\textwidth}
    \includegraphics[width=1\linewidth]{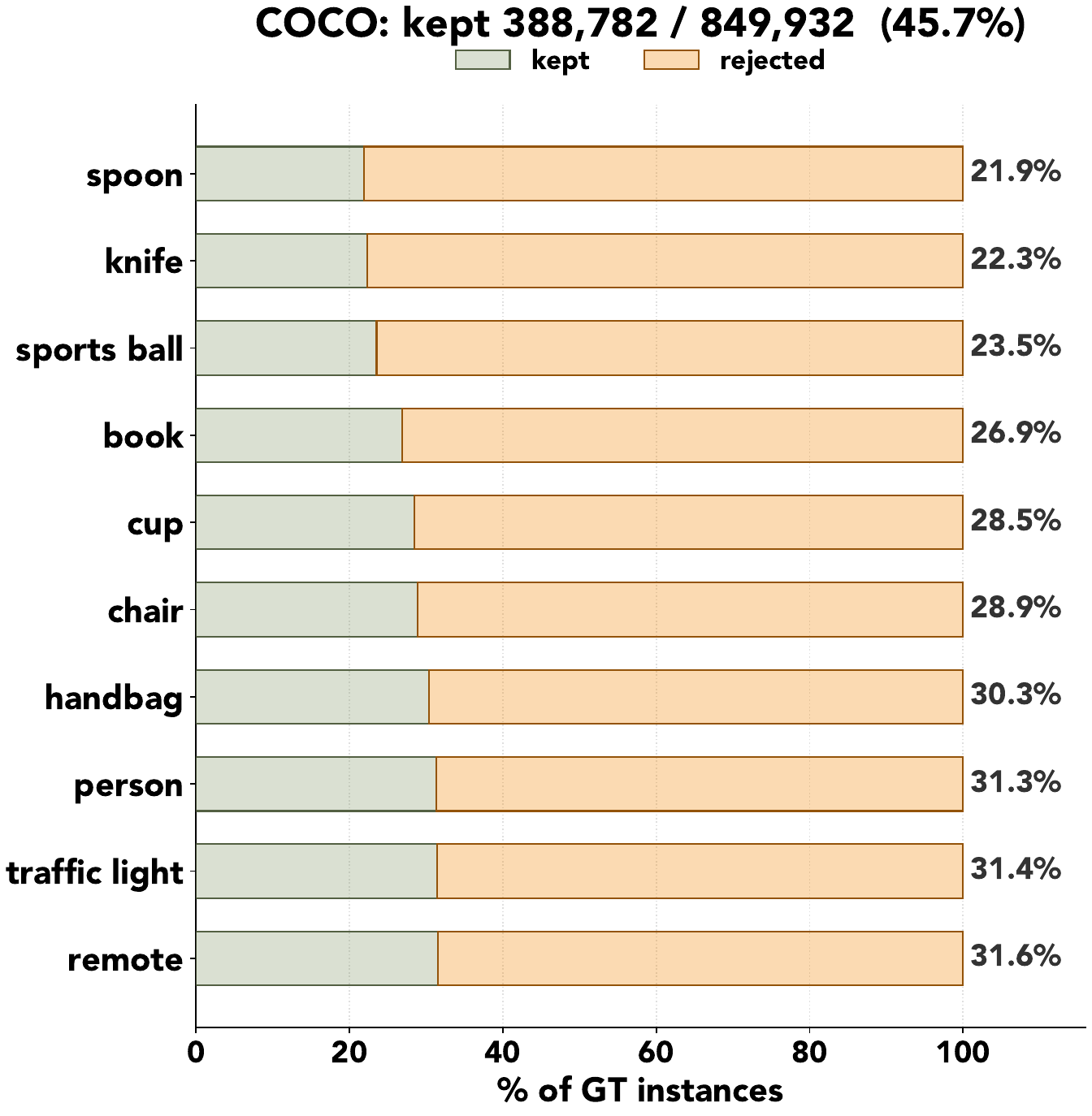}
    \caption{\label{fig:clip_retention_coco}MS COCO}
\end{subfigure}
\begin{subfigure}{0.49\textwidth}
    \includegraphics[width=1\linewidth]{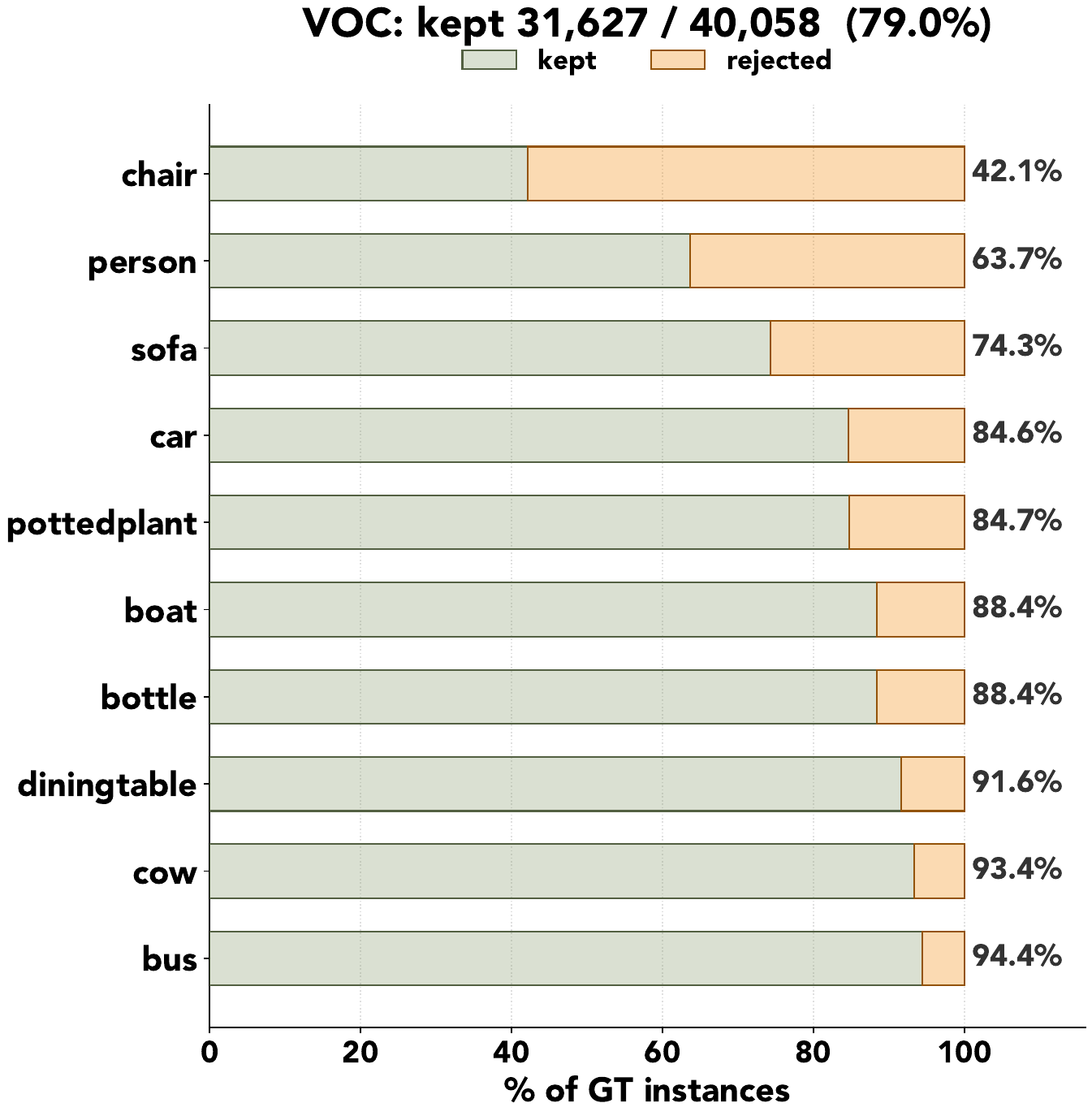}
    \caption{\label{fig:clip_retention_voc}PASCAL VOC}
\end{subfigure}
\caption{\textbf{Per-class retention rate} for the 10 lowest-retention classes on (a) MS COCO and (b) PASCAL VOC, respectively.}
\end{figure}

We apply a crop semantic verification to select only reliable instances as generation references, as illustrated in \S\ref{sec:generation}.
We analyze the retention rate of our CLIP-based crop semantic verification across all classes on both VOC and COCO. \autoref{fig:clip_retention_coco} and \autoref{fig:clip_retention_voc} show the percentage of ground-truth instances that pass the top-$1$ class matching for the $10$ lowest-retention classes on each dataset. On VOC, the verification retains $79.0$\% of all instances overall, with most classes exceeding $80.0$\%. Classes with lower retention, such as \textit{chair} at $42.1$\% and \textit{person} at $63.7$\%, tend to involve small, occluded, or truncated instances whose crops lack sufficient visual information for reliable classification. On COCO, the overall retention rate drops to $45.7$\%, reflecting the larger number of small objects and fine-grained categories in this dataset. Classes such as \textit{spoon} at $21.9$\% and \textit{knife} at $22.3$\% are frequently rejected due to their small size and visual ambiguity when cropped in isolation. 

\begin{figure}[t]
\centering
    \includegraphics[trim={0pt 70pt 0pt 80pt}, clip, width=0.8\linewidth]{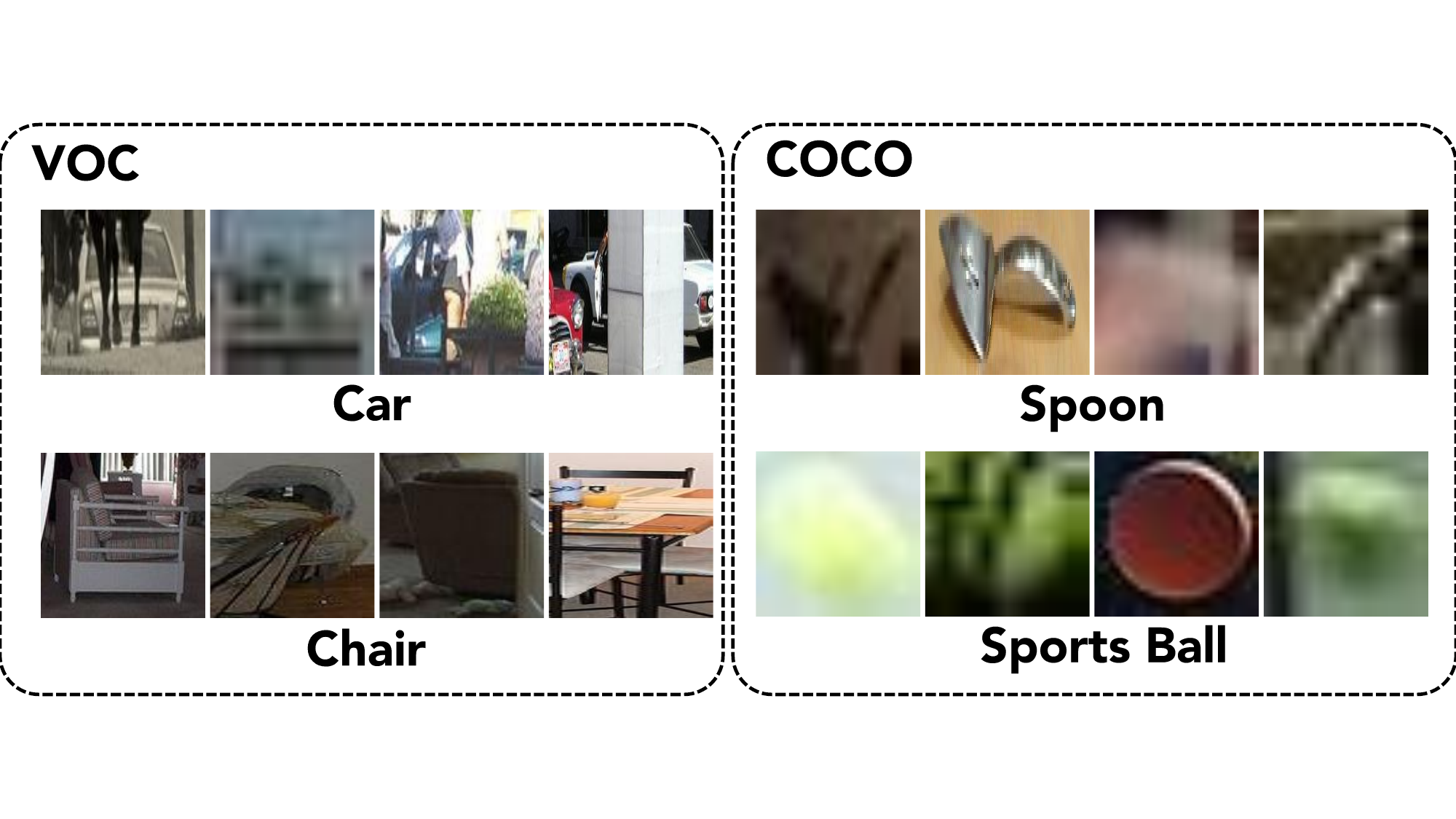}
    \caption{\label{fig:clip_filter_examples}\textbf{Examples of rejected crops} from VOC and COCO.}
\end{figure}

\autoref{fig:clip_filter_examples} visualizes representative rejected crops from both datasets. On VOC, rejected instances often reflect annotation ambiguity or heavy occlusion. For example, some crops labeled as \textit{chair} actually depict sofas, which the CLIP verification correctly identifies as a category mismatch. Other \textit{chair} instances are largely occluded by dining tables, leaving only fragments that are insufficient for reliable classification. On COCO, the dataset contains a much larger set of categories, some of which are inherently small in size, such as \textit{spoon} and \textit{sports ball}. Under certain viewpoints or scene configurations, these objects may occupy only a few pixels in the original image, and their crops contain too little visual detail to be reliably classified or to serve as meaningful reference images for layout-conditioned generation. In both cases, the filtering effectively rejects instances that would introduce noise when serving as references rather than adding useful supervision to the distilled dataset. In such cases, only instance labels and bounding boxes are used as generation conditioning.

\section{Details of the Observer Model}\label{sec:appendix_observer}
We use a DINO observer model~\cite{DINO_det} to perform annotation cleaning. The model is trained on COCO, which is consistent with the setting in OD$^3$~\cite{OD3}, ensuring a fair comparison under the established evaluation protocol. The observer is used only for post-generation annotation filtering, not for layout construction or image synthesis. We choose a transformer-based model as the backbone because its architecture differs from the ResNet-50-based Faster R-CNN detectors used for the main evaluation, thereby reducing direct architectural coupling. We note that even if the observer model is trained on COCO, \ourmethod yields even larger performance improvement over previous methods on VOC, as shown in \autoref{tab:voc_main}.
We additionally study the sensitivity of \ourmethod to the observer detector used for annotation cleaning in \autoref{tab:ablation_observer_model}. As expected, stronger observers produce cleaner annotations and lead to better downstream performance. Meanwhile, the influence of observer models is relatively mild compared with that of the proposed components in \autoref{tab:ablation_component}, especially on the mAP$_{50}$ metric. 

\begin{table}[h]
\centering
\caption{\textbf{Impact of observer model choice}. All experiments use MS-Diffusion-D on COCO at 0.25\% IPD. The evaluation model is Faster R-CNN-50.}
\label{tab:ablation_observer_model}
\small
\setlength{\tabcolsep}{5pt}
\vspace{2pt}
\begin{tabular}{@{}l|ccc@{}}
\toprule
Observer Model & mAP\% & mAP$_{50}$\% & mAP$_{75}$\% \\
\midrule
Faster R-CNN  & $7.4_{\pm0.3}$  & $16.8_{\pm0.3}$ & $5.3_{\pm0.4}$ \\
DINO              & $8.7_{\pm0.3}$ & $16.8_{\pm0.6}$ & $6.8_{\pm0.3}$ \\
\bottomrule
\end{tabular}
\end{table}

\begin{figure}[h]
    \centering
    \includegraphics[trim={0pt 160pt 0pt 150pt}, clip,width=1\linewidth]{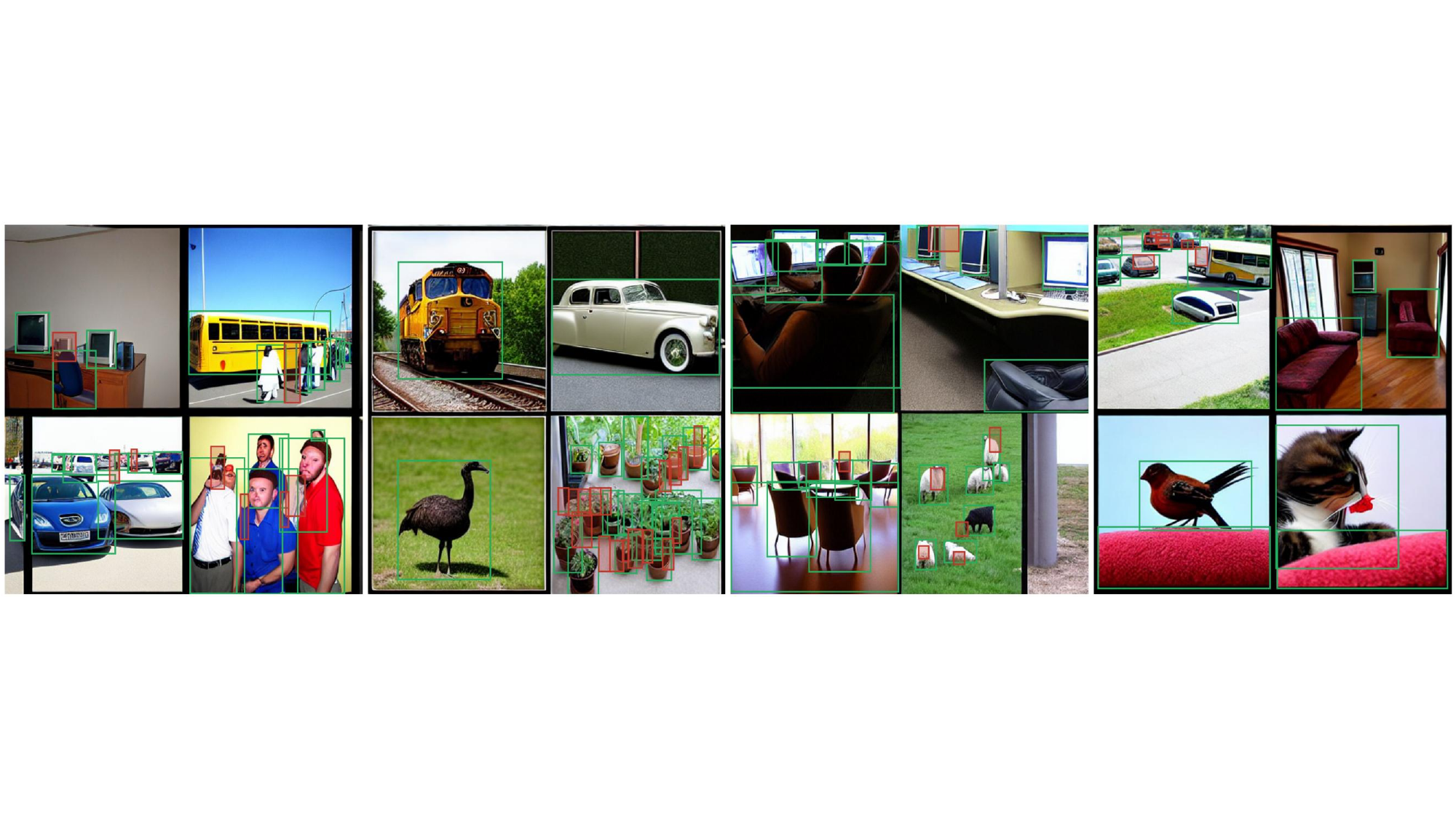}
    \caption{\textbf{Visualization of observer-based annotation cleaning}. Green boxes indicate the final annotation produced by the observer model. Red boxes indicate objects that were specified in the original layout but either failed to be generated or could not be recognized by the observer.}
    \label{fig:Observer_Clean_exp}
\end{figure}

\paragraph{Examples of annotation cleaning} \autoref{fig:Observer_Clean_exp} shows examples of annotation cleaning with the observer model. Green boxes denote final annotations produced by the observer, and red boxes denote objects specified in the original layout but not retained after cleaning. The examples show that layout-conditioned generation may fail in accurately rendering some intended objects. Using the original layout as ground truth would introduce label noise. The observer-based cleaning removes these unreliable annotations and keeps only objects that are actually present and recognizable in the generated images.

\section{Additional Qualitative Results}\label{sec:appendix_qualitative}
\begin{figure}[t]
\centering
    \includegraphics[trim={0pt 50pt 0pt 0pt}, clip, width=1\linewidth]{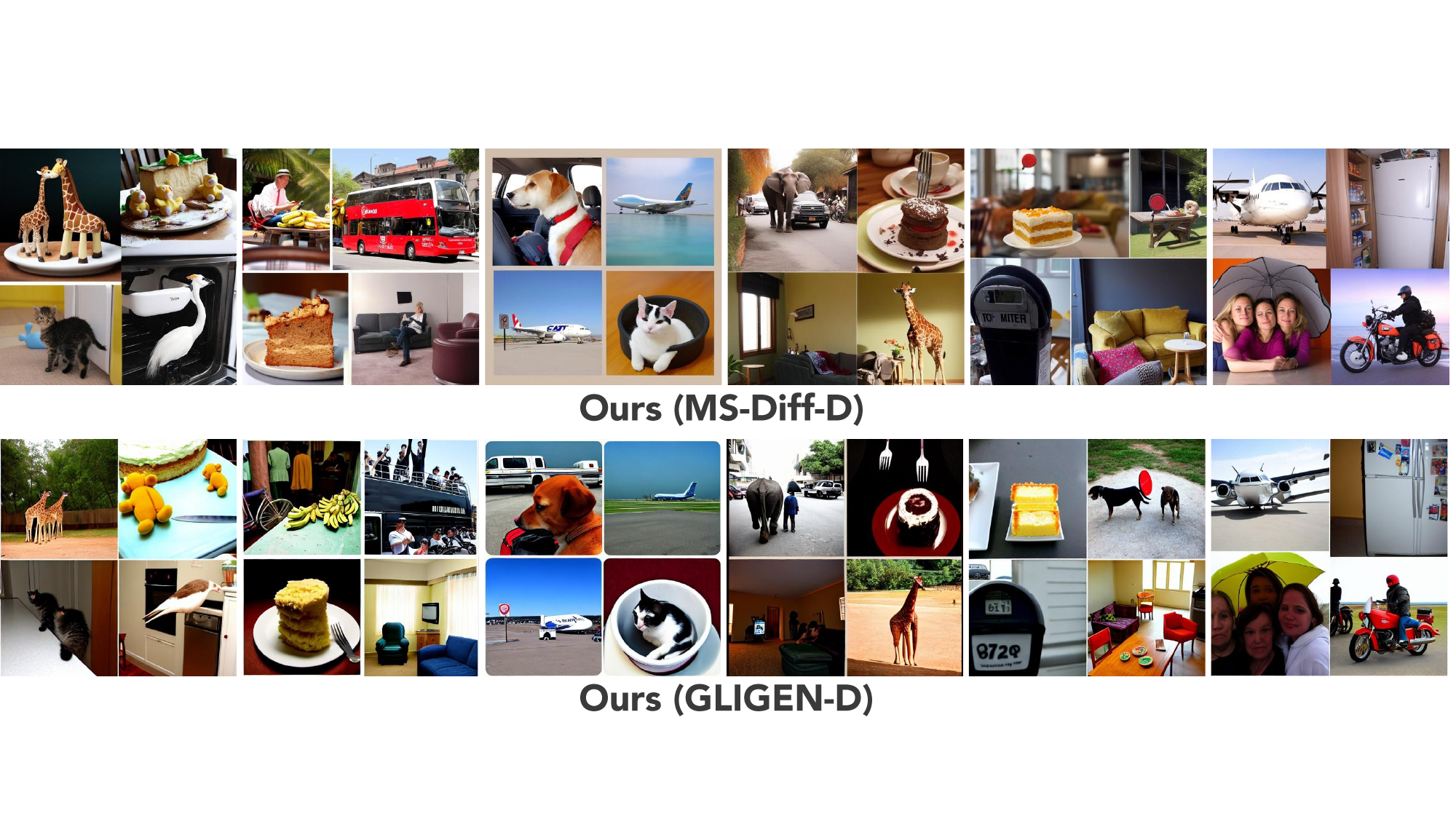}
    \caption{\label{fig:Add_Qualitative_coco}Additional qualitative results of our synthesized images on MS COCO. For each dataset, we show samples generated by MS-Diffusion (top) and GLIGEN (bottom). Each synthetic image contains four quadrants drawn from different scene clusters.}

    \includegraphics[trim={0pt 90pt 0pt 30pt}, clip, width=1\linewidth]{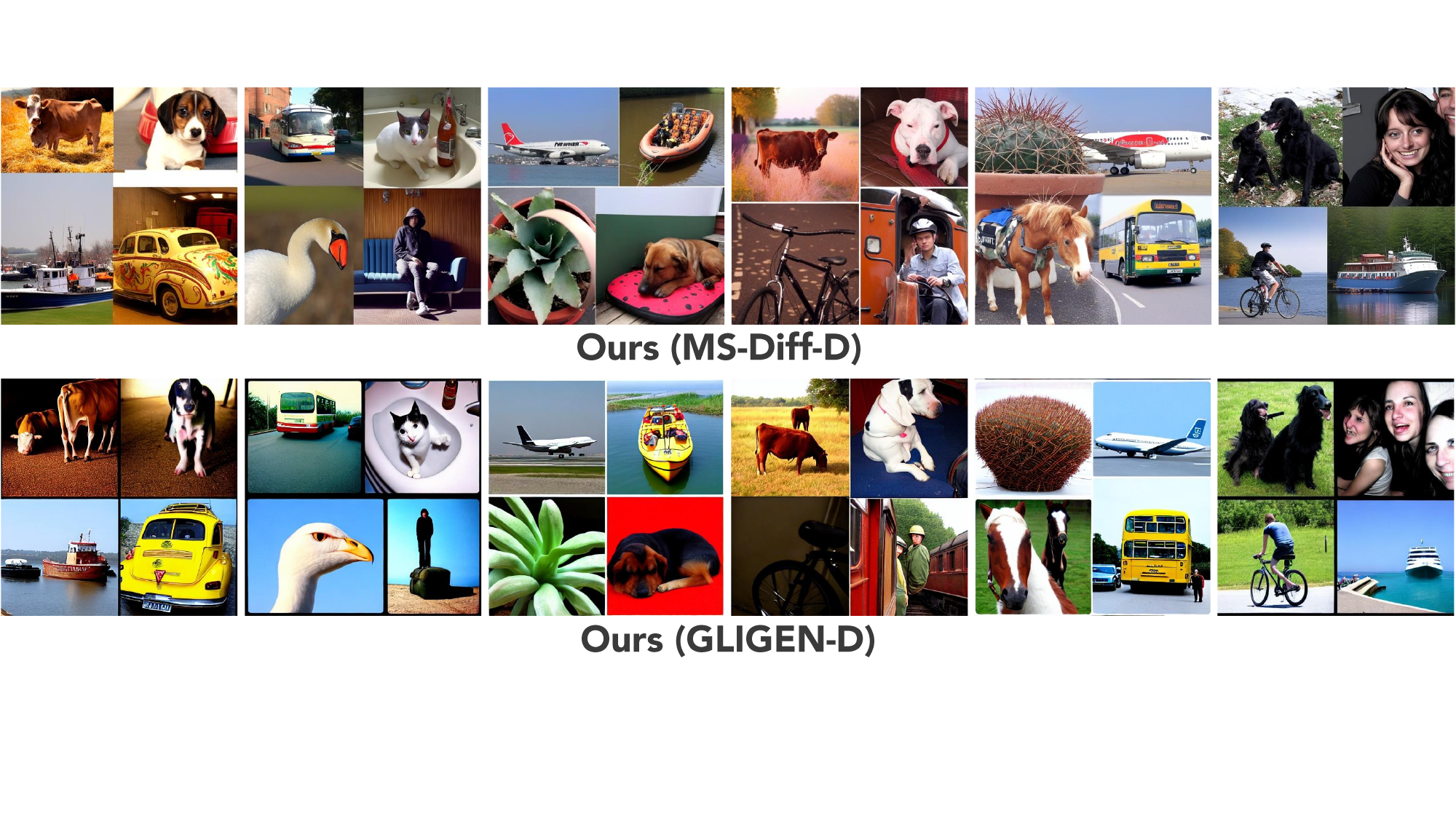}
    \caption{\label{fig:Add_Qualitative_voc}Additional qualitative results of our synthesized images on PASCAL VOC. For each dataset, we show samples generated by MS-Diffusion (top) and GLIGEN (bottom). Each synthetic image contains four quadrants drawn from different scene clusters.}
\end{figure}
We present additional samples of our synthesized images in \autoref{fig:Add_Qualitative_coco} and \autoref{fig:Add_Qualitative_voc} for COCO and VOC, respectively. Across both datasets and both diffusion backends, each synthetic image covers diverse scene types across its four quadrants while maintaining locally coherent object placement within each quadrant.

\section{Broader Impact}\label{sec:appendix_broader_impact}
This work may have positive societal impacts by reducing the computational overhead of training object detectors. It will lower the barrier for training new detection models in domains such as environmental monitoring, agriculture, and scientific imaging.
Thereby, dataset distillation can help detection models to be more accessible to researchers and practitioners with limited resources.
At the same time, the method relies on pretrained generative models and visual encoders, which may inherit biases from their training data and propagate them into the distilled datasets. The use of synthetic images may also amplify spurious visual patterns or reduce coverage of rare and small objects if the generation or filtering process fails. Therefore, deployment of this technique should include careful auditing of generated data and subgroup performance analysis. The used pretrained models and downstream application context should also be considered upon deployment.

%%%%%%%%%%%%%%%%%%%%%%%%%%%%%%%%%%%%%%%%%%%%%%%%%%%%%%%%%%%%

% \newpage
% \input{checklist.tex}

\end{document}